\documentclass[
  sora,
  numberedsections,
  onecolumn
]{ruaarticle}

\usepackage{xspace}
\usepackage{nicefrac}
\usepackage{url}
\usetikzlibrary{fit,decorations.pathreplacing}
\usepackage{pgfplots}
\pgfplotsset{compat=1.18}

\setlist[itemize]{leftmargin=*}
\setlist[enumerate]{leftmargin=*}

\definecolor{rblue}{HTML}{2442C6}
\colorlet{rbluebg}{RuaTableHighlight}
\definecolor{rteal}{HTML}{0D8A89}
\definecolor{rtealbg}{HTML}{E6F7F7}
\definecolor{ramber}{HTML}{B45309}
\colorlet{ramberbg}{RuaAmberSoft}
\definecolor{rcoral}{HTML}{B91C1C}
\definecolor{rcoralbg}{HTML}{FEF2F2}
\definecolor{rpurple}{HTML}{5B2C6F}
\definecolor{rpurplebg}{HTML}{F4ECF7}
\colorlet{rslate}{RuaMuted}
\colorlet{rslatebg}{RuaCodeBg}
\colorlet{rborder}{RuaLine}
\colorlet{rowtint}{RuaTableZebra}

\makeatletter
\DeclareRobustCommand\onedot{\futurelet\@let@token\@onedot}
\def\@onedot{\ifx\@let@token.\else.\null\fi\xspace}

\def\vs{\emph{vs}\onedot}

\makeatother

\newcommand{\model}{WeaveWAM\xspace}
\newcommand{\lingbot}{LingBot-Video-MoE-30B-A3B\xspace}
\newcommand{\qwen}{Qwen3-VL\xspace}
\newcommand{\wanvae}{Wan~VAE\xspace}
\newcommand{\prope}{PRoPE\xspace}
\newcommand{\rot}{\mathrm{rot6d}}

\newcommand{\SE}{\mathrm{SE}(3)}
\newcommand{\SO}{\mathrm{SO}(3)}
\newcommand{\E}{\mathbb{E}}

\newcommand{\para}[1]{\paragraph{#1}}

\title{WeaveWAM: Weaving Public Human and Robotic Data into a Causal World Action Model}
\runningtitle{WeaveWAM}

\author[1,2]{Guanjie Chen}
\author[1]{Runjia Qian}
\author[1]{Zile Wang}
\author[1,3]{Kai Zou}
\author[1,4]{Jiaxing Li}
\author[1,4]{Fan Wu}
\author[1]{Yuhan Zhou}
\author[1]{Boyi Jiang}
\author[1,4]{Yunyi Li}
\author[1]{Yuzhong Wu}
\author[1]{Fan Xie}
\author[1]{Yaokun Li}
\author[1,5]{Xingyu Lai}
\author[7]{Jihai Zhang}
\author[1,7]{Zidong Wang}
\author[1]{Ping Liu}
\author[6]{Jingqi Tong}
\author[6]{Yurong Mou}
\author[1]{Zexiang Liu}
\author[1]{Fei Kang}
\author[1]{Mengyin An}
\author[1]{Jiancheng He}
\author[1]{Hua Xue}
\author[1]{Bolun Wang}
\author[4]{Yu Cheng}
\author[1\dagger]{Yang Liu}
\author[1\dagger]{Yaohui Wang}
\author[1\dagger]{Yangguang Li}

\makeatletter
\renewcommand\affiliationformat[2][]{{\normalfont\fontsize{8.3pt}{11.5pt}\selectfont \ifstrempty{#1}{}{$^{#1}$}#2}}
\renewcommand\affiliation[2][]{\rua@addtolist[#1]{#2}{\affiliationlist}{\affiliationformat}{\hspace{0.52em}}}
\makeatother
\affiliation[1]{Riemann Dynamics}
\affiliation[2]{Shanghai Jiao Tong University}
\affiliation[3]{University of Science and Technology of China\protect\\}
\affiliation[4]{Nanyang Technological University}
\affiliation[5]{Tsinghua University}
\affiliation[6]{Fudan University}
\affiliation[7]{The Chinese University of Hong Kong}

\authornote{$^{\dagger}$Corresponding authors.}
\authorlinks{\ruaproject{https://guanjiechen118.github.io/WeaveWAM/}}

\usepackage{float,ragged2e}
\pdfauthor{Guanjie Chen et al.}

\providecommand{\symbf}[1]{\boldsymbol{#1}}

\definecolor{jade}{HTML}{00766D}
\newcommand{\caplead}[1]{\textbf{#1.}}
\newcommand{\tablelayout}[1]{%
 \setlength{\tabcolsep}{5pt}\renewcommand{\arraystretch}{#1}%
 \setlength{\aboverulesep}{2pt}\setlength{\belowrulesep}{2pt}%
 \setlength{\heavyrulewidth}{.65pt}\setlength{\lightrulewidth}{.32pt}%
 \arrayrulecolor{RuaMuted}}
\newcommand{\head}[1]{\leavevmode{\bfseries\color{RuaInk}#1}}
\newcommand{\focus}[1]{\leavevmode{\bfseries\color{rblue}#1}}
\newcommand{\best}[1]{{\bfseries #1}}
\newcommand{\noteunder}[1]{\par\vspace{3pt}{\raggedright\normalfont\small\color{RuaMuted}#1\par}}
\newcolumntype{Y}{>{\RaggedRight\arraybackslash}X}

\AtBeginBibliography{\setlength{\emergencystretch}{2em}}

\AtBeginDocument{\setlength{\emergencystretch}{2em}}

\begin{abstract}
Scaling generalist world action models (WAMs) has outgrown robot teleoperation alone, making public human, handheld, and robotic videos a compelling foundation.
Yet weaving them faces moving head versus fixed robot cameras, unstructured narrations and articulated hands versus grippers and heterogeneous actions, and future-video latency before acting.
We present \textbf{\mbox{\model}}, a $\sim$31B causal WAM pre-trained and mid-trained \textbf{exclusively on publicly available open-source and open-access data}, coupling a sparse video backbone with a compact action expert under asymmetric block-causal attention that separates self-generated visual goals from action-conditioned future dynamics for sparse goal reuse and video-free closed-loop updates.
Anchored at the sequence origin without task duration upfront, this self-generated goal decouples horizon from refresh rate, unifying episode-terminal and periodic local guidance while staying robust to imperfect goals via noisy and dropout training.
Across four stages, a curated data engine processes 60,000+ hours of egocentric video via camera-jump filtering, 3D hand-camera reconstruction, and VLM-audited anti-hindsight captions with radial $\tanh$ \prope, then bridges low-motion hands to grippers and unifies filtered robot logs into observed end-effector trajectories.
Downstream, \model reaches \textbf{96.37\%} on RoboTwin~2.0 (highest overall among baselines), \textbf{28.53\%} bare (\textbf{31.48\%} with low-touch harnesses) in exploratory RoboDojo evaluation, and \textbf{90.0\%} / \textbf{80.0\%} real-world dual-arm success on one RTX~5090 under W4A16 (\textbf{37.8 to 50.0 actions/s}).
Together, weaving public human and robotic data builds a scalable foundation for generalist manipulation without proprietary teleoperation fleets.
\end{abstract}

\teaserfigure{\captionsetup{type=figure}
\includegraphics[width=0.98\linewidth]{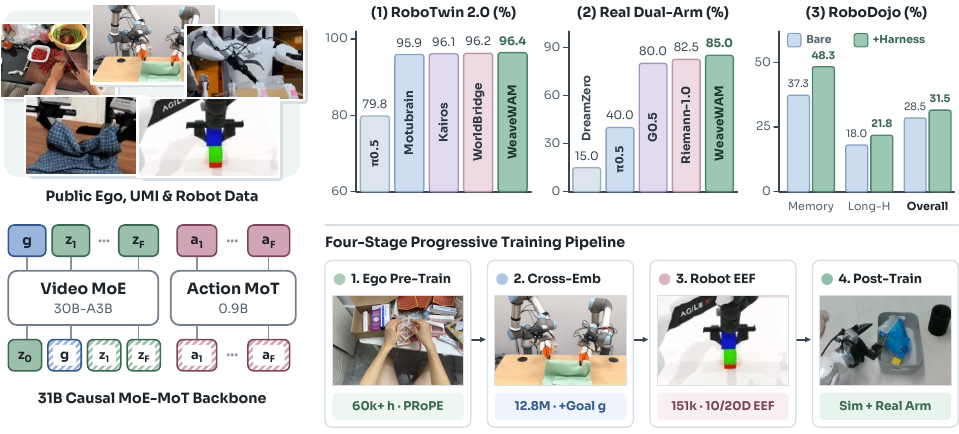}
\caption{\caplead{Overview of \model and headline results} \textit{Left}: publicly available egocentric, UMI, simulated, and robotic corpora train a $\sim$31B causal MoE-MoT world action model. \textit{Top right}: headline success rates on RoboTwin~2.0 (96.37\% overall, 50 tasks), real-world dual-arm control (85.0\% SR / 97.1\% PSR), and RoboDojo (28.5\% bare vs.\ 31.5\% with three low-touch harnesses). \textit{Bottom right}: four-stage training from egocentric \prope pre-training through cross-embodiment and observed EEF training to deployment.}
\label{fig:overview}
}

\begin{document}
\maketitle

\clearpage
\setcounter{tocdepth}{3}
\tableofcontents
\clearpage

\section{Introduction}
\label{sec:intro}

World action models (WAMs)~\cite{hu2024video,guo2026vpp2,liao2025genie,kim2026cosmospolicy,yuan2026fastwam,ma2026dit4dit,li2026lingbotva,ye2026dreamzero,agibot2026geact2} extend vision-language-action (VLA) policies~\cite{brohan2023rt,kim2024openvla,black2024pi_0,intelligence2025pi_} by inheriting physical priors from video foundation models~\cite{wan2025wan,agarwal2025cosmos,yang2025cogvideox,ma2026lingbotvideo}, grounding control in predictive scene dynamics rather than direct observation-to-action mapping alone.
Yet robot teleoperation remains costly and confined to narrow scenes, leaving robot-only policies brittle under novel instructions, rearrangements, and contact mechanics~\cite{zhou2025liberopro,li2025vlas,mishra2026understanding}.
By contrast, first-person human videos capture everyday bimanual, deformable, and fluid interactions at massive scale~\cite{grauman2022ego4d,buildai2025egocentric100k,ropedia2026xperience10m,punamiya2026egoverse}.
Alongside growing public UMI~\cite{chi2024umi,zhang2026hyembodied}, simulation~\cite{liu2023libero,nasiriany2024robocasa,mu2025robotwin1,chen2025robotwin2}, glove~\cite{psibot2025syndata}, and multi-embodiment robot corpora~\cite{collaboration2023openx,khazatsky2024droid,bu2025agibot,tian2025interndata,jiang2025galaxea,wu2025robocoin,wu2025robomind}, a central question arises: \emph{can a generalist WAM be pre-trained and mid-trained exclusively on publicly available open-source and open-access research corpora, without proprietary teleoperation fleets?}

Weaving human and robotic domains into one actionable world model confronts three cross-domain barriers.
First, \textbf{viewpoint and camera-motion divergence}: human videos entangle bimanual motion with continuous 6-DoF head turns and locomotion, whereas static multiview camera encodings destabilize under monocular SLAM noise and misalign with fixed robot cameras.
Second, \textbf{semantic, morphological, and control-space heterogeneity}: coarse or hindsight-contaminated narrations obscure bimanual roles and encourage short-horizon shortcuts~\cite{guo2026vpp2}, while 20-DoF human hands must bridge to parallel-jaw grippers across disparate robot control rates and action spaces.
Third, \textbf{world-modeling latency versus closed-loop control}: bidirectional video planners~\cite{chen2025large,zhang2026qwen} chained with inverse dynamics~\cite{du2024learning,guo2026vpp2} or full video denoising before acting incur heavy runtime latency, whereas naive action co-training can erode visual generalization~\cite{mishra2026understanding,zhang2026uam}.

\begin{figure}[htbp]
\centering
\includegraphics[width=\linewidth]{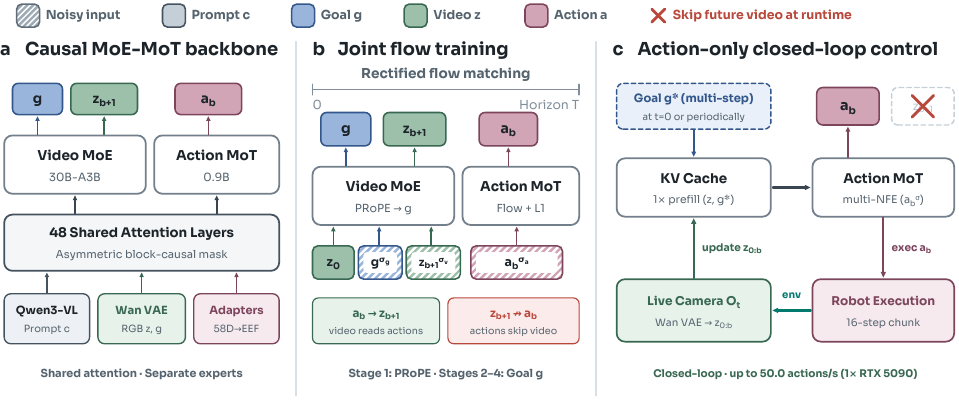}
\caption{\caplead{Unified architecture with joint flow training and action-only control} (a)~\model couples a 30B-A3B Video MoE with a 0.9B Action MoT across 48 shared block-causal attention layers, paired with frozen \qwen, \wanvae, and embodiment adapters. (b)~Under rectified flow matching, future video conditions on actions while noisy actions never read future video. (c)~At deployment, a multi-step visual goal $\mathbf{g}^*$ is sampled at $t{=}0$ (or periodically) and cached; each chunk prefills live views $\mathbf{z}_{0:b}$ once into the KV cache and denoises 16 actions solely on Action MoT without generating future video.}
\label{fig:intro_architecture}
\end{figure}

To address these barriers, we present \textbf{\model}, a $\sim$31B causal WAM built on \lingbot~\cite{ma2026lingbotvideo} (30B total / 3B active video parameters), pre-trained and mid-trained \textbf{exclusively on publicly available research data} (Figure~\ref{fig:overview}).
Three architectural principles unify these stages (Figure~\ref{fig:intro_architecture}).
First, a \textbf{block-wise causal Mixture-of-Transformers (MoT)}~\cite{liang2025mixture} trained by rectified flow matching~\cite{lipman2023flow} couples the sparse video backbone with a video-initialized action expert under an \textbf{asymmetric block-causal attention mask} (Figure~\ref{fig:architecture}(b)): future video conditions on actions during training to internalize dynamics, while action queries never read future video, letting closed-loop deployment cache live observations once and \textbf{skip future video generation completely}.
Second, Stage~1-exclusive \textbf{Block-Aligned Extrinsic \prope}~\cite{li2025prope} with radial $\tanh$ translation compression cancels intra-block head motion and prevents locomotion gradient blow-ups, yet reduces algebraically to standard attention on fixed cameras so \prope can be removed cleanly in robotic stages.
Third, a self-generated, separately noised \textbf{visual goal latent} at the sequence origin from Stage~2 onward separates what \emph{should} happen (the visual goal) from what \emph{will} happen given the robot's actions (action-conditioned future video).
Paired with embodiment adapters, calibrated fingertip-to-gripper projection, and continuous physical-time positional encoding~\cite{su2024roformer}, this asymmetric dependency reuses one visual goal across multiple closed-loop updates informed by live camera observations, enabling sparse goal generation with frequent, video-free control.

\model weaves public data through a \textbf{progressive four-stage curriculum} (Figure~\ref{fig:overview}):
\begin{itemize}
    \item \textbf{Stage 1: Egocentric Pre-Training (Section~\ref{sec:ego_pretrain}).}
    We adapt the backbone to causal generation and jointly train video and 58D hand motion on 60,000+ hours of public first-person video (Egocentric-100K~\cite{buildai2025egocentric100k}, Xperience-10M~\cite{ropedia2026xperience10m}, EgoVerse~\cite{punamiya2026egoverse}, Ego4D~\cite{grauman2022ego4d}), using camera-jump filtering, head-compensated kinematics, VLM-audited anti-hindsight captions, and radial $\tanh$ \prope.
    \item \textbf{Stage 2: Cross-Embodiment Pre-Training (Section~\ref{sec:cpt_midtrain}).}
    We enable the visual goal latent, and mix shorter, near-stationary, low-head-motion human hand segments from Stage~1 with exoskeleton gloves~\cite{psibot2025syndata}, UMI, simulation, and multi-embodiment robot corpora under power-law balancing, routing residual head motion into the human action head and projecting fingertips onto calibrated gripper apertures.
    \item \textbf{Stage 3: Observed End-Effector Mid-Training (Section~\ref{sec:cpt_midtrain}).}
    We curate 17 public robot and UMI sources and standardize heterogeneous logs into future \emph{observed end-effector (EEF) poses and gripper trajectories}, aligning EEF adapters before scene-grounded full-model tuning.
    \item \textbf{Stage 4: Simulation Post-Training and Single-GPU Real Control (Sections~\ref{sec:post_training} and~\ref{sec:post_real}).}
    We specialize the Stage~3 model on RoboTwin~2.0~\cite{chen2025robotwin2} and RoboDojo~\cite{chen2026robodojo}  with visual history memory, then deploy it to physical dual-arm manipulation with video-MoE NVFP4 quantization on one RTX~5090.
\end{itemize}

Across egocentric foresight, simulation, and real hardware, \model validates both open-data weaving and asymmetric causal control.
In Stage~1, radial $\tanh$ \prope with camera-break filtering eliminates 144-GPU locomotion divergence and lowers held-out 3D wrist error across head rotations (Section~\ref{sec:exp_ego}).
On RoboTwin~2.0 (50 tasks, 10,000 disjoint episodes), \model reaches \textbf{96.68\%} clean, \textbf{96.06\%} randomized, and \textbf{96.37\%} overall success rate, the highest overall rate among compared baselines (Section~\ref{sec:post_robotwin}).
On RoboDojo (54 suites), \model with history memory achieves \textbf{28.53\%} bare SR (32.33 Score) and \textbf{31.48\%} SR (35.28 Score) with three low-touch static harnesses, reported as an exploratory capability and efficiency-foresight analysis since supplementary demonstrations are included (Section~\ref{sec:post_robodojo}).
On a \textbf{physical Tianji Marvin dual-arm robot} powered by one RTX~5090, \model achieves \textbf{90.00\%} cube-stacking SR (97.50\% progress) and \textbf{80.00\%} desk-organization SR (96.67\% progress), sustaining \textbf{37.76 to 49.95 actions/s} ($1.26\times$ to $1.66\times$ real-time at 30\,Hz) under undistilled 10-step W4A16 integration (Section~\ref{sec:post_real}).

In summary, our primary contributions are threefold:
\begin{enumerate}
    \item \textbf{A public-data four-stage weaving paradigm.}
    We show that strong generalist WAMs can be pre-trained and mid-trained exclusively on publicly available human, UMI, simulated, and robotic corpora via a 60,000+ hour anti-hindsight VLM-audited data engine, calibrated finger-to-gripper bridging, and unified observed EEF standardization.
    \item \textbf{A goal-conditioned asymmetric causal MoE-MoT architecture.}
    We couple a sparse video backbone with a compact action expert whose asymmetric attention separates self-generated visual goals from action-conditioned future dynamics, enabling sparse goal reuse and frequent, video-free closed-loop updates alongside Stage~1-exclusive radial $\tanh$ \prope for clean head-motion transfer.
    \item \textbf{End-to-end validation from egocentric priors to real-time single-GPU control.}
    We reach the highest overall 96.37\% rate on RoboTwin~2.0, diagnose long-horizon memory and execution bottlenecks across 54 RoboDojo suites, and deliver high-success real-world dual-arm manipulation with an undistilled $\sim$31B WAM running above real-time on a single RTX~5090.
\end{enumerate}

\section{Learning Manipulation Priors from Public Human Video}
\label{sec:ego_pretrain}

Stage~1 learns generalizable manipulation priors from large-scale public first-person human video before any robotic adaptation, covering the Stage~1 causal MoE-MoT backbone, public egocentric data engine, Block-Aligned Extrinsic \prope, flow-matching stability, and held-out evaluations.

\subsection{Causal MoE-MoT Architecture for Egocentric Modeling}
\label{sec:ego_arch}

\subsubsection{Dual-Branch Sparse Video and Action Backbone}
\label{sec:backbone}
We build on the 48-layer \lingbot~\cite{ma2026lingbotvideo} Diffusion Transformer~\cite{peebles2023scalable} ($d_v = 2{,}048$, 16 heads $\times$ 128 channels, 128 routed experts with top-8 routing plus 1 shared expert, $\sim$3B active video parameters, stabilized by auxiliary-loss-free bias updates~\cite{wang2024auxiliary}; Figure~\ref{fig:ego_architecture}(a)), paired with a frozen 16-channel \wanvae~\cite{wan2025wan} ($4\times$ temporal stride) and frozen \qwen~\cite{bai2025qwen3}.
After adapting \lingbot to block-wise causal generation, we attach a video-initialized 48-layer \textbf{MoT action branch}~\cite{liang2025mixture} ($\sim$0.9B parameters, $d_a = 768$, SwiGLU~\cite{shazeer2020glu} width $2{,}304$) projecting into the shared $16\times 128$ attention space, with masked embodiment-specific input/output heads bridging human and robot action spaces.

\subsubsection{Asymmetric Block-Causal Sequence Layout}
\label{sec:ego_layout}
In Stage~1 (before adding visual goals in Stage~2, Section~\ref{sec:goal_arch}), each clip follows an interleaved block-causal sequence of up to $F \le 16$ blocks ($10.67\text{\,s}$ on a uniform 6\,Hz RGB / 24\,Hz action grid, 16 actions $\mathbf{a}_b$ per 4-frame video latent $\mathbf{z}_{b+1}$, standard 3D RoPE~\cite{su2024roformer}; Figure~\ref{fig:ego_architecture}(b)):
\begin{equation}
    \Big[\,\mathbf{c}_{\text{vlm}},\; \mathbf{z}_0,\; \big\{\mathbf{s}_b,\; \mathbf{a}_b,\; \mathbf{a}_b^{\sigma_a},\; \mathbf{z}_{b+1},\; \mathbf{z}_{b+1}^{\sigma_v}\big\}_{b=0}^{F-1}\,\Big].
    \label{eq:ego_sequence_layout}
\end{equation}
Under the asymmetric block-causal mask, noisy action queries $\mathbf{a}_b^{\sigma_a}$ attend only to prefix and clean history $(\mathbf{z}_{0:b}, \mathbf{s}_{0:b}, \mathbf{a}_{<b})$ and never read future video $\mathbf{z}_{b+1}^{\sigma_v}$, while noisy video $\mathbf{z}_{b+1}^{\sigma_v}$ additionally conditions on block action $\mathbf{a}_b$.

\begingroup\setlength{\intextsep}{6pt}
\begin{figure}[htbp]
\centering
\includegraphics[width=\linewidth]{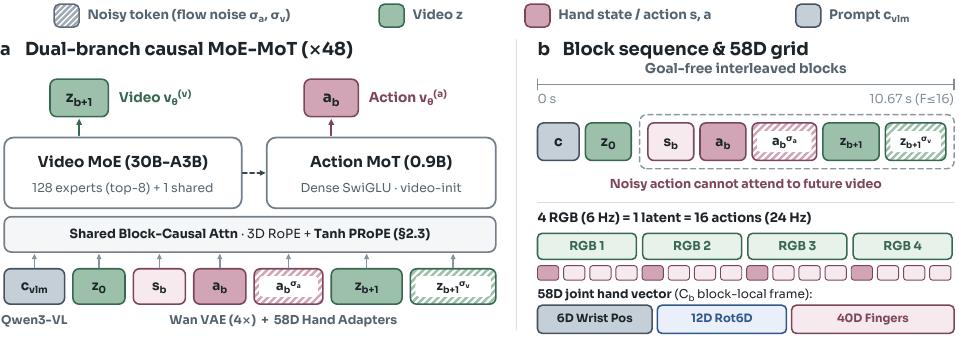}
\caption{\caplead{Stage~1 egocentric dual-branch MoE-MoT architecture} (a)~Frozen \qwen and \wanvae encoders pair with 58D hand adapters across 48 shared block-causal attention layers (with Stage~1-only radial $\tanh$ \prope, Section~\ref{sec:prope}), branching into the 30B-A3B Video MoE and video-initialized 0.9B Action MoT; hatched tokens denote flow-noised inputs ($\sigma_a, \sigma_v$). (b)~Goal-free interleaved block layout on a 6\,Hz RGB / 24\,Hz action grid (16 actions per video latent), where noisy action queries cannot attend to future video.}
\label{fig:ego_architecture}
\end{figure}

\endgroup

\subsection{Public Egocentric Data Engine}
\label{sec:ego_data}

Our Stage~1 egocentric data engine converts raw public first-person recordings into synchronized video-action-caption triplets through two parallel streams for 3D geometry and language auditing (Figure~\ref{fig:data_pipeline}).

\begingroup\setlength{\intextsep}{5pt}
\begin{figure}[htbp]
\centering
\includegraphics[width=\linewidth]{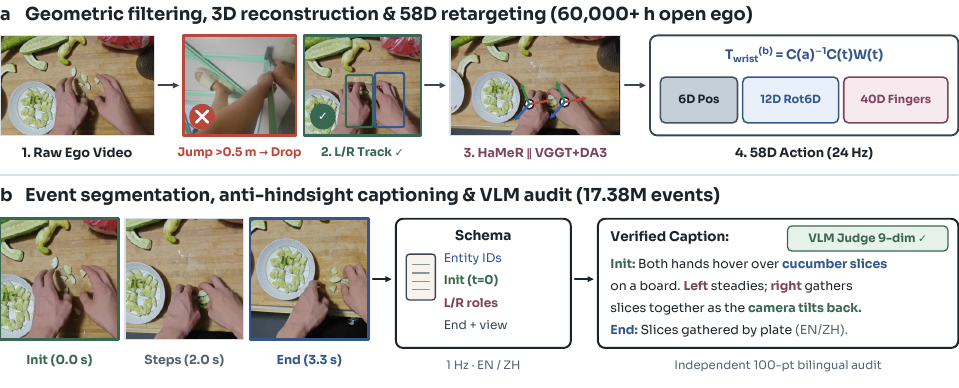}
\caption{\caplead{Stage~1 egocentric data processing pipeline} Two parallel streams convert 60,000+ hours of publicly available first-person recordings into 17.38M synchronized triplets. (a)~\textbf{Geometry and action}: raw clips undergo $>0.50\text{\,m}/100\text{\,ms}$ camera-jump quarantine, L/R hand tracking, parallel 3D reconstruction (HaMeR~\cite{pavlakos2024hamer} $\parallel$ VGGT~\cite{wang2025vggt} + DA3~\cite{lin2025da3}), and block-local 58D retargeting ($T_{\text{wrist}}^{(b)} = C(a)^{-1}C(t)W(t)$). (b)~\textbf{Captioning and audit}: segmented events receive anti-hindsight bilingual captions (\texttt{Init} grounded in Frame~0, L/R roles, viewpoint shifts, observable \texttt{End}) verified by an independent 9-dimension, 100-point VLM judge (Table~\ref{tab:app_rubric}).}
\label{fig:data_pipeline}
\end{figure}

\endgroup

\subsubsection{Public Corpora and Geometric Filtering}
\label{sec:ego_corpora}

Stage~1 curates over \textbf{60,000 hours} ($\sim$418k videos) from four publicly available open-source and open-access egocentric datasets: \textbf{Egocentric-100K}~\cite{buildai2025egocentric100k}, \textbf{Xperience-10M}~\cite{ropedia2026xperience10m}, \textbf{EgoVerse}~\cite{punamiya2026egoverse}, and \textbf{Ego4D}~\cite{grauman2022ego4d}.
Because raw in-the-wild recordings vary widely in capture stability and monocular tracking quality, we discard corrupted streams and quarantine clips exhibiting abrupt camera-extrinsic jumps exceeding $0.50\text{\,m}$ within $100\text{\,ms}$.
As illustrated in Figure~\ref{fig:data_pipeline}(a), valid clips pass through bilateral hand tracking and parallel 3D reconstruction combining HaMeR~\cite{pavlakos2024hamer} for 3D hand geometry with VGGT~\cite{wang2025vggt} and Depth Anything~3~\cite{lin2025da3} for metric camera trajectories and scene depth.
The filtered corpus yields \textbf{17.38M pre-segmented manipulation events} ($\sim$45.6k event-hours), each pairing single-view RGB video with 3D head-camera poses and retargeted 20-DoF bilateral hand kinematics.

\subsubsection{Anti-Hindsight Structured Captioning and Verification}
\label{sec:captioning}

Coarse task labels leave bimanual coordination, contact transitions, and observable endpoints underspecified, creating severe semantic ambiguity when predicting future video and 58D hand motion from the initial frame $I_0$ encoded by \qwen.
To provide unambiguous language conditioning, Qwen3.8-27B processes 1\,Hz timestamped frames per event into a \textbf{traceable structured record} comprising persistent entity IDs, a Frame-0 initial boundary state, time-ordered bimanual state transitions, and an observable final state.
These fields assemble into visually grounded bilingual (\texttt{en}/\texttt{zh}) dense captions following a consistent \emph{initial state, action sequence, final state} template that preserves stable object identities and conveys matching actions, relations, and uncertainty across both languages.

Annotation enforces four evidence-aware principles detailed in Appendix~\ref{app:caption_judge}:
(i)~\textbf{anti-hindsight boundary grounding}, keeping the event-wide entity registry separate from Frame~0 so later-visible objects or contacts never leak backward into the initial state;
(ii)~\textbf{explicit bimanual roles}, tracking performer-frame left/right active and assisting roles (steadying, supporting, handovers) alongside tools and source-target relations;
(iii)~\textbf{conservative specificity under uncertainty}, distinguishing touching, grasping, lifting, placing, and releasing while refusing to hallucinate unseen steps across occlusions or clip cutoffs; and
(iv)~\textbf{viewpoint-aware coverage}, separating manipulation from camera-induced motion relative to stable scene references.
An independent VLM judge audits each language separately against the event frames on a \textbf{100-point, nine-dimension binary rubric} (90 P0 factual/coverage points and 10 P1 attribute/consistency points; Appendix~\ref{app:caption_judge}, Table~\ref{tab:app_rubric}) before verifying cross-language agreement, using dimension-level failure feedback to refine captioning prompts.

\subsubsection{Head-Motion-Compensated Bimanual Hand Space}
\label{sec:ego_space}

Each 16-step Stage~1 block encodes proprioceptive state and target actions in a unified \textbf{58D vector} comprising bilateral 3D wrist positions (6D), continuous 6D wrist rotations $\rot$~\cite{zhou2019continuity} (12D), and 20-DoF dexterous finger joint angles for each hand (40D), predicted jointly per block.
Because raw camera-frame trajectories entangle hand motion with continuous head turns and walking, we express wrist targets inside block $b$ (starting at tick $a = 16b$) in the block-start head-camera frame:
\begin{equation}
    T_{\text{wrist}}^{(b)}(t) = C(a)^{-1}\, C(t)\, W(t),
    \label{eq:head_comp}
\end{equation}
where $C(t), W(t) \in \SE$ denote camera-to-world and wrist-in-camera poses.
Anchoring all 16 ticks to a common block-local frame decouples intra-block head parallax and aligns directly with Block-Aligned \prope (Section~\ref{sec:prope}).
Wrist positions and finger angles are normalized by mapping 1st to 99th percentiles to $[-1, 1]$, paired with aspect-preserving letterboxed single-view canvases ($480\times 272$ or $400\times 304$).

\subsection{Block-Aligned Extrinsic PRoPE for 6-DoF Head Motion}
\label{sec:prope}
Human egocentric demonstrations entangle bimanual manipulation with continuous 6-DoF head motion: across a 410k-video valid-clip audit of Stage~1, cumulative head rotation over a 10.67\,s window reaches $\text{p95}=110.1^\circ$ ($\text{p99}=172.9^\circ$) and walking translation reaches $10.1$ to $11.2\text{\,m}$.
Three naive \prope~\cite{li2025prope} designs fail at 30B scale:
(1)~assigning window-origin identity $P_{\text{act}}=I_4$ applies $P_{\text{act}}(b)P_{\text{vid}}(b)^{-1}=\mathrm{w2c}_b^{-1}$, rotating current observations backward into stale $C_0$ against $C_b$-frame action targets (Eq.~\eqref{eq:head_comp});
(2)~including camera intrinsics $K_t$ injects a 5\,Hz monocular SLAM focal-breathing artifact (92.6\% of clips) and causes a $2.16\times$ step-0 gradient shock against $I_4$ action/text tokens; and
(3)~unbounded linear translation accumulates $\sigma_{\max}(P_i)\approx\|t_i\|$ over 10.67\,s windows, triggering attention entropy collapse ($5.87\to 0.39$\,nats), $81\times$ to $740\times$ gradient explosion, and a 79\% to 90\% drop in post-normalization output cosine similarity (down to $0.210$ and $0.103$, Figure~\ref{fig:prope}(b)).

\begingroup\setlength{\intextsep}{7pt}
\begin{figure}[htbp]
\centering
\includegraphics[width=\linewidth]{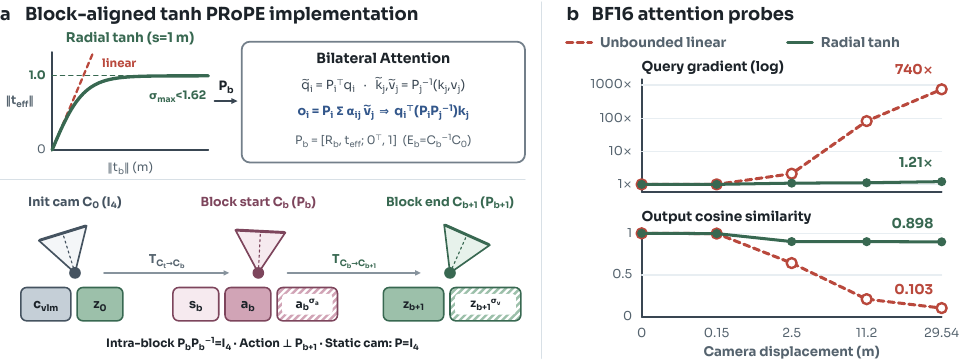}
\caption{\caplead{Block-aligned radial $\tanh$ \prope and BF16 probes} (a)~Window-referenced extrinsics $E_b = C_b^{-1}C_0$ undergo radial $\tanh$ compression ($s=1.0\text{\,m}$, strictly bounding $\sigma_{\max}<\phi\approx 1.619$ and $\kappa<\phi^2\approx 2.619$). Binding $I_4$ to prefix tokens, $P_b$ to block-$b$ states/actions, and $P_{b+1}$ to ending video yields intra-block cancellation, bounded cross-block conditioning, causal immunity, and clean stationary-camera removal ($P=I_4$). (b)~BF16 probes across displacements up to $29.54\text{\,m}$ compare query gradient amplification and output cosine similarity.}
\label{fig:prope}
\end{figure}

\endgroup

To resolve all failure modes while allowing \prope to be removed smoothly in Stages~2 to~4, we formulate \textbf{Block-Aligned Extrinsic \prope with Smooth Radial $\tanh$ Compression}.
Fixing the window reference to $C_0$, each block boundary $b$ defines an $\SO$-orthonormalized transform $E_b = \mathrm{w2c}_b = C_b^{-1}C_0$ ($E_0=I_4$).
Before forming $P_b$ and its exact inverse $P_b^{-1}$, we compress the translation column $t_b$ radially ($s=1.0\text{\,m}$, $t_{\text{eff}}=\mathbf{0}$ if $t_b=\mathbf{0}$) and apply the bilateral operator with output inverse projection inside attention:
\begin{equation}
    \begin{aligned}
    t_{\text{eff}} &= s\tanh\!\Big(\frac{\|t_b\|_2}{s}\Big)\frac{t_b}{\|t_b\|_2}, \qquad
    P_b = \begin{bmatrix} R_b & t_{\text{eff}} \\ \mathbf{0}^\top & 1 \end{bmatrix}, \\[3pt]
    \tilde{\mathbf{q}}_i &= P_i^\top \mathbf{q}_i,\quad \tilde{\mathbf{k}}_j = P_j^{-1}\mathbf{k}_j,\quad \tilde{\mathbf{v}}_j = P_j^{-1}\mathbf{v}_j,\quad \mathbf{o}_i = P_i\sum_j\alpha_{ij}\tilde{\mathbf{v}}_j.
    \end{aligned}
    \label{eq:prope_form}
\end{equation}
As illustrated in Figure~\ref{fig:prope}(a), assigning $I_4$ to text/$\mathbf{z}_0$, $P_b$ to $\mathbf{s}_b$ and block-$b$ actions, and $P_{b+1}$ to ending video $\mathbf{z}_{b+1}$ provides four structural properties:
(i)~\textbf{intra-block head-motion cancellation} ($P_b P_b^{-1}=I_4$ to machine precision, aligning with Eq.~\eqref{eq:head_comp});
(ii)~\textbf{bounded cross-block relative conditioning} (expressing prior tokens relative to active frame $C_b$ in compressed translation coordinates);
(iii)~\textbf{causal immunity} blocking future $P_{b+1}$ from action queries while giving future video $\mathbf{z}_{b+1}^{\sigma_v}$ compressed relative-viewpoint conditioning from $C_b$ to $C_{b+1}$; and
(iv)~\textbf{bounded conditioning and clean removal in Stages~2 to~4}: radial $\tanh$ preserves 97.1\% single-vector norm fidelity within $0.30\text{\,m}$ while strictly bounding $\sigma_{\max}(P_b)<\phi\approx 1.619$ and $\kappa(P_b)<\phi^2\approx 2.619$ (paired with post-remap camera-break gating), and on stationary cameras ($\mathrm{w2c}_b\equiv I_4$, matching 12.7\% to 20.9\% of Stage~1 windows) Eq.~\eqref{eq:prope_form} reduces algebraically to standard attention, allowing \prope to be removed cleanly in Stages~2 to~4 without attention-operator mismatch.

\vspace{-2mm}
\subsection{Flow-Matching Optimization and Large-Scale Stability}
\label{sec:ego_training}

We train all continuous modalities under a unified rectified flow-matching objective and verify large-scale numerical stability under aggressive head motion on 144 GPUs.

\para{Rectified Flow-Matching Objective.}
Across all stages of \model, continuous modalities ($\mathbf{a}, \mathbf{z}$, and visual goals $\mathbf{g}$ from Stage~2 onward) are trained with rectified flow matching~\cite{lipman2023flow}.
Given clean target $\mathbf{x}$, noise $\symbf{\epsilon} \sim \mathcal{N}(\mathbf{0}, \mathbf{I})$, and $\sigma \in [0, 1]$, we form $\mathbf{x}_\sigma = (1 - \sigma)\mathbf{x} + \sigma\symbf{\epsilon}$ and minimize masked velocity error over valid channels $M$:
\begin{equation}
    \mathcal{L}_{\text{flow}}(\mathbf{x}) = \E_{\sigma, \symbf{\epsilon}}\!\Big[\tfrac{1}{|M|}\big\|M \odot \big(\mathbf{v}_{\theta}(\mathbf{x}_{\sigma}, \sigma, \mathbf{c}) - (\symbf{\epsilon} - \mathbf{x})\big)\big\|_2^2\Big].
    \label{eq:fm_loss}
\end{equation}
Together with an auxiliary masked $L_1$ clean-action reconstruction term $\mathcal{L}_{\text{rec}} = \|M \odot (\hat{\mathbf{a}}_0 - \mathbf{a})\|_1 / |M|$ where $\hat{\mathbf{a}}_0 = \mathbf{a}_{\sigma_a} - \sigma_a \mathbf{v}_{\theta}^{(a)}$, the general multi-modal objective is
\begin{equation}
    \mathcal{L} = \lambda_{\text{act}}\,\mathcal{L}_{\text{act}} + \lambda_{\text{vid}}\,\mathcal{L}_{\text{vid}} + \lambda_{\text{goal}}\,\mathcal{L}_{\text{goal}} + \lambda_{\text{rec}}\,\mathcal{L}_{\text{rec}},
    \label{eq:total_loss}
\end{equation}
with $\lambda_{\text{goal}} = 0$ in Stage~1. All stages optimize Eq.~\eqref{eq:total_loss} with AdamW~\cite{loshchilov2019decoupled} ($\beta_1=0.9$, $\beta_2=0.95$, weight decay $0.01$, gradient clip $1.0$) and maintain an FP32 EMA ($\text{decay}=0.999$).

\para{Stage 1 Pre-Training Schedule.}
After causal adaptation of \lingbot and initialization of the MoT branch, we jointly train video and 58D hand motion on the four publicly available egocentric corpora (60,000+ hours, Section~\ref{sec:ego_corpora}). A window contains up to 16 blocks (10.67\,s).
\qwen encodes $I_0$ and the event caption (10\% text dropout, always retaining $I_0$). Radial $\tanh$ \prope compensates for head motion (Section~\ref{sec:prope}), and intra-block horizon weighting sharpens finger and wrist estimates over 16 steps.

\para{Numerical Stability at 144-GPU Scale.}
Figure~\ref{fig:prope}(b) summarizes BF16 attention probes on long locomotion and SLAM windows ($11.2$ to $29.5\,\mathrm{m}$), where unbounded \texttt{linear} \prope amplifies single-layer gradients $81\times$ to $740\times$ and degrades post-normalization output cosine similarity by 79\% to 90\%.
In 144-GPU (18$\times$8 A800) training of the 30B-A3B backbone, unbounded \texttt{linear} \prope triggers repeated post-warmup gradient spikes and rapidly diverges ($\text{grad\_norm}=\infty$).
By contrast, radial $\tanh$ \prope ($s=1.0\,\mathrm{m}$) with post-remap camera-break filtering maintains finite, well-conditioned optimization (0 NaN/Inf, post-warmup gradients strictly below the $1.0$ clip threshold with max $0.885$ and median $0.077$) and lowers the matched training joint loss ($0.5\text{A}+0.5\text{V}$) from $0.0649$ to $0.0578$ relative to training without \prope.

\subsection{Egocentric Scaling and PRoPE Evaluation}
\label{sec:exp_ego}

Before introducing robot trajectories, we evaluate Stage~1 priors via held-out validation scaling, large-head-turn \prope ablations, and unseen bimanual rollouts.

\para{Validation Loss and Wrist Trajectory Comparison.}
Figure~\ref{fig:ego_scaling}(a) tracks held-out flow-matching losses over training, showing clear decreases across Video, Action, and Joint losses in the shaded interval with Block-Aligned Tanh \prope.
In 40-step open-loop rollouts over 6.67\,s conditioned on recorded head poses (Figure~\ref{fig:ego_scaling}(b)), the Tanh \prope checkpoint lowers mean 3D bilateral wrist MAE on the held-out validation clips spanning $0.1^\circ$ to $30.6^\circ$ head turns from 193.6\,mm to 132.4\,mm (\textbf{$-31.6\%$}, consistent with improved head-motion alignment while noting differing training durations).

\begingroup\setlength{\intextsep}{6pt}
\begin{figure}[!htb]
\centering
\includegraphics[width=\linewidth]{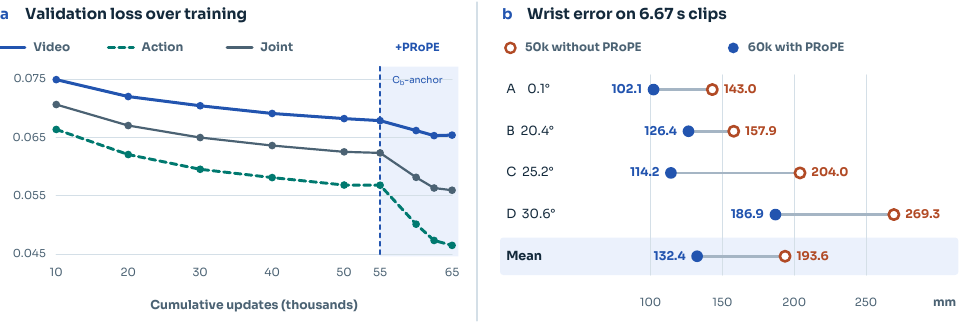}
\caption{\caplead{Stage~1 validation scaling and head-turn wrist error} (a)~Held-out validation flow-matching losses over training; shading marks the interval with Block-Aligned Tanh \prope, and Joint averages Video and Action losses. (b)~3D bilateral wrist MAE on held-out 6.67\,s validation clips spanning $0.1^\circ$ to $30.6^\circ$ head turns under identical recorded head poses and 40-step open-loop rollouts (noting differing training durations between the compared checkpoints).}
\label{fig:ego_scaling}
\end{figure}

\endgroup

\begin{figure}[!tb]
\centering
\includegraphics[width=0.90\linewidth]{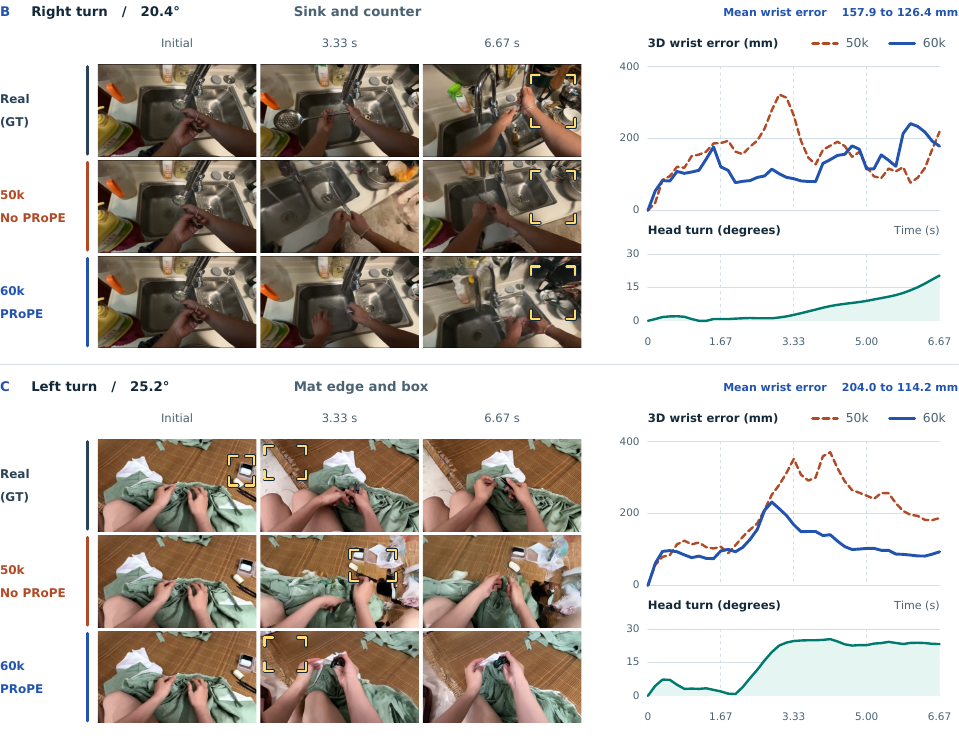}
\caption{\caplead{Open-loop forecasts under head turns over 6.67\,s} Predictions over 41 frames (10 latents) condition on $I_0$, the event caption, and recorded head-camera poses. Brackets highlight the counter in Clip~B and the mat edge and box in Clip~C, while the green trace tracks head rotation; without \prope, wrist error exceeds 300\,mm in Clip~B and reaches 352\,mm at 3.33\,s (peaking at 371\,mm) in Clip~C.}
\label{fig:prope_ablation}
\end{figure}

Qualitatively, Figure~\ref{fig:prope_ablation} highlights two failure modes without \prope: spurious horizon tilt and missed viewpoint rotation in Clip~B, and a pinned foreground object lagging behind a left head turn in Clip~C. With Block-Aligned Tanh \prope, the horizon stays level at rest and scene parallax tracks recorded head turns with substantially lower wrist error.

\begin{figure}[!tbp]
\centering
\includegraphics[width=0.86\linewidth]{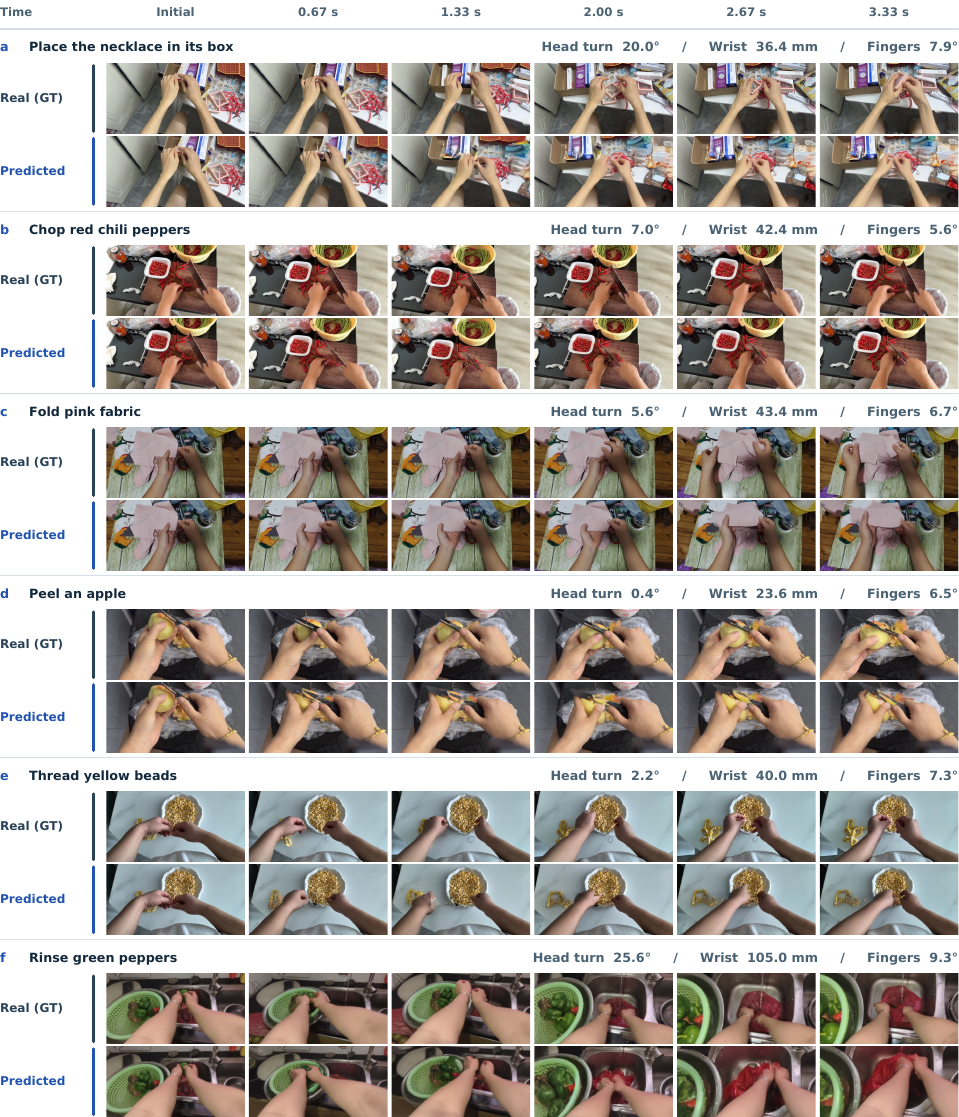}
\caption{\caplead{Six held-out 3.33\,s egocentric forecasts} Each recorded 21-frame (5-latent) sequence (GT) appears above its open-loop prediction conditioned on $I_0$, the event caption, and recorded head poses; reported wrist and finger MAEs average over the full clip.}
\label{fig:stage1_gallery}
\end{figure}

\para{Held-Out Egocentric Rollouts.}
On the held-out validation set (3.33\,s open-loop 40-step rollouts from $I_0$, event caption, and recorded head poses), Stage~1 achieves \textbf{74.8\,mm} 3D wrist MAE and \textbf{8.72$^\circ$} 40-DoF finger-angle MAE.
Figure~\ref{fig:stage1_gallery} illustrates six unseen forecasts spanning rigid object placement, knife cutting, cloth folding, peeling, bead threading, and water-hand interaction under head turns up to $25.6^\circ$, demonstrating coherent bimanual foresight across rigid, deformable, and fluid dynamics prior to robot training.

\section{Bridging Human and Robot Domains: Cross-Embodiment Training}
\label{sec:cpt_midtrain}

Starting from the Stage~1 egocentric checkpoint, Stages~2 and~3 bridge human manipulation priors into generalist multi-embodiment robotic control through cross-embodiment pre-training and observed end-effector mid-training, using exclusively publicly available open-source and open-access research corpora.

\subsection{Goal-Conditioned Actions and Action-Conditioned World Prediction}
\label{sec:goal_arch}

Transitioning from moving-head human video to multi-embodiment robotics introduces three targeted adaptations on the Stage~1 backbone (Figure~\ref{fig:architecture}):

\begingroup\setlength{\intextsep}{6pt}
\begin{figure}[htbp]
\centering
\includegraphics[width=\linewidth]{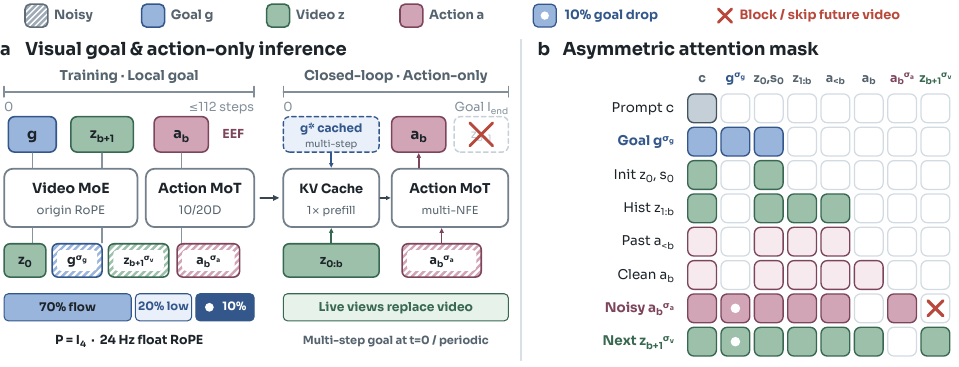}
\caption{\caplead{Goal-conditioned architecture and asymmetric attention (Stages~2 and~3)} (a)~Clean visual goal $\mathbf{g} = \mathcal{E}_{\text{mode}}(I_{\text{end}})$ and flow-noised $\mathbf{g}^{\sigma_g}$ (encoded from the reference end frame during training and sampled from initial context at test time), with the 70/20/10 noise/dropout schedule, Stage~2 to~3 transitions ($P{=}I_4$, 24\,Hz float RoPE, unified EEF), and action-only closed-loop inference. (b)~Asymmetric 8$\times$8 block-causal mask (rows: queries; columns: keys): the noisy goal latent $\mathbf{g}^{\sigma_g}$ attends only to itself and the initial context $(\mathbf{c}_{\text{vlm}}, \mathbf{z}_0, \mathbf{s}_0)$, white dots mark 10\% goal dropout, and $\times$ blocks noisy actions from reading future video.}
\label{fig:architecture}
\end{figure}

\endgroup

\para{Seamless Removal of Stage~1 \prope.}
Because fixed robot cameras lack continuous 6-DoF head rotation, we \textbf{remove \prope from Stage~2 onward}; Eq.~\eqref{eq:prope_form} reduces algebraically to standard attention when $\mathrm{w2c}_b \equiv I_4$, avoiding operator mismatch.
Stage~2 human samples draw shorter, near-stationary segments whose residual intra-block head motion is routed to a 9D relative camera-pose target in the human adapter rather than shared attention.

\para{Continuous 24\,Hz Float-Time RoPE.}
To unify heterogeneous control rates across Stages~2 to~4 (10 to 50\,Hz, including 25\,Hz ARX-X5, 30\,Hz AgiBot, and 50\,Hz ALOHA-AgileX) without integer rounding drift, discrete frame indices are replaced by a continuous \textbf{24\,Hz float-time RoPE} clock~\cite{su2024roformer} ($t_{\text{RoPE}} = t_{\text{sec}} \times 24 / 4$).

\para{Explicit Visual Goal Conditioning and Asymmetric Factorization.}
From Stage~2 onward, we insert a separately noised \textbf{visual goal latent} $\mathbf{g} = \mathcal{E}_{\text{mode}}(I_{\text{end}})$ (\wanvae posterior mode of the target frame) at the context origin over $F \le 7$ blocks ($A=16$ actions $\mathbf{a}_b$ per future latent $\mathbf{z}_{b+1}$):
\begin{equation}
    \Big[\,\mathbf{c}_{\text{vlm}},\; \mathbf{g}^{\sigma_g},\; \mathbf{z}_0,\; \big\{\mathbf{s}_b,\; \mathbf{a}_b,\; \mathbf{a}_b^{\sigma_a},\; \mathbf{z}_{b+1},\; \mathbf{z}_{b+1}^{\sigma_v}\big\}_{b=0}^{F-1}\,\Big].
    \label{eq:sequence_layout}
\end{equation}
Pre-training uses a 70/20/10 goal schedule: ordinary flow noise (70\%), low noise $\sigma_g \in [0.01, 0.1]$ (20\%), and masked goal visibility to action/video tokens (10\%), while supervising $\mathbf{g}$ across all draws.
In the asymmetric block-causal mask (Figure~\ref{fig:architecture}(b)), $\mathbf{g}^{\sigma_g}$ attends only to itself and the initial context $(\mathbf{c}_{\text{vlm}}, \mathbf{z}_0, \mathbf{s}_0)$, noisy actions read $(\mathbf{h}_b, \mathbf{g}^{\sigma_g}, \mathbf{c}_{\text{vlm}})$ while blocked from the current clean action block and future video, and future video conditions explicitly on clean actions $\mathbf{a}_b$.
Writing $\mathbf{h}_b$ for the interaction history up to block $b$, this yields a three-factor generative dependency:
\begin{equation}
    \underbrace{p(\mathbf{g} \mid \mathbf{h}_0, \mathbf{c}_{\text{vlm}})}_{\text{Goal Prediction}}
    \cdot \prod_{b=0}^{F-1}
    \underbrace{p(\mathbf{a}_b \mid \mathbf{h}_b, \mathbf{g}, \mathbf{c}_{\text{vlm}})}_{\text{Goal-Conditioned Action}}
    \,
    \underbrace{p(\mathbf{z}_{b+1} \mid \mathbf{h}_b, \mathbf{g}, \mathbf{a}_b, \mathbf{c}_{\text{vlm}})}_{\text{Action-Conditioned Dynamics}},
    \label{eq:goal_factorization}
\end{equation}
assigning distinct causal roles to what \emph{should} happen ($\mathbf{g}$), what the robot should do ($\mathbf{a}_b$), and what \emph{will} happen given those actions ($\mathbf{z}_{b+1}$), while preserving video-free closed-loop execution (Section~\ref{sec:real_runtime}).

\para{Decoupled Temporal Scales and Imperfect-Goal Robustness.}
Origin-anchored RoPE places $\mathbf{g}$ at the sequence origin without requiring task duration upfront, decoupling \textbf{goal horizon}, \textbf{goal refresh interval}, and \textbf{action chunk horizon} across regimes: local segment ends ($\le 112$ action steps, spanning $N/f$ seconds at effective action rate $f$) in Stages~2 and~3, episode-terminal goals at $t{=}0$ on RoboTwin~2.0, terminal goals re-estimated every 2 blocks ($\sim 1.28\text{\,s}$) on RoboDojo, and local goals refreshed every 7 blocks ($\sim 3.73\text{\,s}$) on the physical robot.
Deployment thus amortizes compute at two levels: reusing one sparse visual goal across multiple live-feedback action chunks and reusing the observation KV cache within each chunk (Section~\ref{sec:real_runtime}).
Moreover, because $\mathbf{g}$ is an uncertain self-generated variable, the 70/20/10 schedule trains reliable execution under imperfect or occluded goals, supporting test-time medoid selection, stall refresh, and late goal deactivation (Section~\ref{sec:post_robotwin}).

\subsection{Public Cross-Embodiment Data and Action Unification}
\label{sec:robot_data}

Table~\ref{tab:data_overview} summarizes the public corpora across Stages~1 to~3 (complete inventories in Appendix~\ref{app:datasets}, Tables~\ref{tab:app_stage2} and~\ref{tab:app_eef}), followed by Stage~2 finger-to-gripper projection, Stage~3 observed EEF standardization.

\vspace{-2mm}
\para{Stage 2: Public Cross-Embodiment Corpus and Balancing.}
\textbf{Stage~2} unites:
(i)~shorter, near-stationary Stage~1 human hand trajectories and PsiBot SynData exoskeleton gloves~\cite{psibot2025syndata};
(ii)~handheld UMI gripper datasets~\cite{chi2024umi,zhang2026hyembodied};
(iii)~simulated suites including LIBERO~\cite{liu2023libero}, RoboCasa~\cite{nasiriany2024robocasa}, and RoboTwin~1.0~\cite{mu2025robotwin1}; and
(iv)~public single-arm, bimanual, and humanoid robot datasets~\cite{bu2025agibot,tian2025interndata,jiang2025galaxea,khazatsky2024droid,collaboration2023openx,wu2025robocoin,wu2025robomind}.
We exclude candidate sources with action-caption mismatch rates above $30\%$, yielding \textbf{27 public embodiment interfaces} (\textbf{12.84M windows}), sampled with power-law weight $w_i \propto N_i^{0.43}$ capped at $10\times$ natural share.

\para{Stage 3: Curated Public Robot and UMI Mid-Training Corpus.}
\textbf{Stage~3} curates \textbf{17 public robotic and UMI embodiments} (11 bimanual, 6 single-arm; Table~\ref{tab:app_eef}), comprising \textbf{150,872 windows} (173.49 window-hours) partitioned deterministically by episode with verified observed EEF trajectories and detailed captions.

\begin{table}[htbp]
\centering
\caption{\caplead{Public corpora across Stages 1 to 3} Stage~2 subtotals may differ by 0.01M windows due to rounding (Appendix~\ref{app:datasets}).}
\label{tab:data_overview}
\footnotesize
\tablelayout{1.15}
\begin{tabularx}{\linewidth}{@{}>{\columncolor{white}[0pt][\tabcolsep]}l l Y >{\columncolor{white}[\tabcolsep][0pt]}r@{}}
\toprule
\head{Stage} & \head{Source family} & \head{Supervision or source} & \head{Scale} \\
\midrule
1 & Egocentric video & 58D hands and 17.4M captioned events & 60,000+\,h \\
\midrule
2 & Human hands and gloves & Stage~1 hands and PSI Glove (SynData)~\cite{psibot2025syndata} & 2.48M windows \\
  & Handheld grippers & UMI DualGripper & 4.81M windows \\
  & Simulation & LIBERO, RoboCasa and RoboTwin~1.0 & 0.71M windows \\
  & Robots & AgiBot, InternData, DROID, OXE, RoboCOIN & 4.83M windows \\
\rowcolor{rowtint}
  & \head{All 27 interfaces} & Windows across all sources & \head{12,836,664 windows} \\
\midrule
3 & Robot and UMI data & 11 dual-arm and 6 single-arm sources, 173.49\,h & 150,872 windows \\
\bottomrule
\end{tabularx}
\end{table}

\para{Finger-to-Gripper Mapping (Stage 2).}
\label{sec:representations}
To bridge 20-DoF human hands to parallel-jaw grippers, each hand's 3D thumb, index, and middle fingertips ($\mathbf{p}_{\text{th}}, \mathbf{p}_{\text{idx}}, \mathbf{p}_{\text{mid}}$) map to a normalized scalar aperture $g_h(t) \in [0, 1]$:
\begin{align}
    d_h(t) &= \min\!\Big(\|\mathbf{p}_{\text{th}}^{(h)}(t) - \mathbf{p}_{\text{idx}}^{(h)}(t)\|_2,\; \|\mathbf{p}_{\text{th}}^{(h)}(t) - \mathbf{p}_{\text{mid}}^{(h)}(t)\|_2\Big), \nonumber \\
    g_h(t) &= \operatorname{clip}\!\left(\frac{d_h(t) - d_{\text{close}}}{d_{\text{open}} - d_{\text{close}}},\; 0,\; 1\right), \quad h \in \{\text{L}, \text{R}\},
    \label{eq:hand_to_gripper}
\end{align}
where $d_{\text{close}}$ and $d_{\text{open}}$ are fitted offline per hand as the 1st and 99th training-split percentiles and frozen.
This compacts the human representation to 29D (18D block-relative wrists, 2D gripper apertures, and 9D relative head poses, 1st to 99th percentile normalized), while robot/UMI rotations use $\rot$.

\para{Standardized Observed EEF Space (Stage 3).}
Native robot logs contain heterogeneous action formats, including joint targets and controller-specific increments.
To establish a consistent prediction target, Stage~3 standardizes all 17 curated public robotic and UMI sources to \textbf{future observed end-effector trajectories}.
Each arm is represented by a 3D position, a continuous 6D rotation ($\rot$), and a 1D gripper value, resulting in \textbf{10D per arm} and \textbf{20D for bimanual platforms}.
Trajectories remain in each robot's native coordinate frame and are normalized separately for each source.
Position normalization uses a minimum standard deviation of $0.01\text{\,m}$, and normalized values are clipped to $\pm 5$.

\para{Aspect-Preserving Multi-Canvas Layouts.}
We organize video observations into stage-specific canvases using letterboxing to preserve the original aspect ratios.
Whereas Stage~1 uses single-view egocentric canvases ($480\times 272$ or $400\times 304$, Section~\ref{sec:ego_space}), Stages~2 and~3 use three equal-area multi-view canvas layouts, with resolutions of $320\times 384$, $384\times 320$, and $480\times 256$.
Each multi-view layout yields 480 spatial tokens per latent, maintaining a consistent spatial token count across the three canvas configurations.

\para{Window-Level Sub-Captions (Stages 2 and 3).}
To align language supervision with local manipulation windows ($\le 112$ steps), Stage~2 extends the Stage~1 Qwen3.8-27B captioning pipeline with streamlined local descriptions pairing coarse task labels with scene state, key objects, and window actions.
For the curated Stage~3 EEF corpus, we upgrade window-level sub-captioning to the GPT-6.1~Sol API to obtain more accurate local action and object descriptions.
Before encoding, deterministic cleanup strips non-manipulation metadata and audits against future-step or numeric-command leakage, while training randomly drops the coarse task field with probability $p=0.3$ to limit reliance on coarse labels.

\subsection{Cross-Embodiment Pre-Training and End-Effector Mid-Training Schedule}
\label{sec:cpt_training}

Both Stage~2 cross-embodiment pre-training and Stage~3 end-effector mid-training optimize the rectified flow-matching and clean-action $L_1$ objective in Eqs.~\eqref{eq:fm_loss} and~\eqref{eq:total_loss} with AdamW and FP32 EMA ($\text{decay}=0.999$). Table~\ref{tab:stage_summary} summarizes the progressive four-stage training schedule.

\para{Stage 2: Goal-Conditioned Cross-Embodiment Pre-Training.}
Continuing from Stage~1 without \prope and with the noisy visual goal enabled, we draw up to 7 blocks from the 27 public interfaces ($\sim$12.8M windows) on three equal-area 480-token canvases. UMI, simulation and robot samples share this format with Stage~1 hands and PsiBot SynData gloves~\cite{psibot2025syndata} via Eq.~\eqref{eq:hand_to_gripper}.
We regularize multi-block rollouts with independent non-initial state dropout ($p=0.1$, keeping $\mathbf{s}_0$) and prompt dropout, optimizing Eq.~\eqref{eq:total_loss} with $(\lambda_{\text{act}}, \lambda_{\text{vid}}, \lambda_{\text{goal}}, \lambda_{\text{rec}}) = (0.8, 0.2, 0.2, 0.1)$.

\para{Stage 3: High-Quality Robot EEF Mid-Training.}
Stage~3 standardizes native actions to observed EEF motion (10D single-arm / 20D bimanual) across 17 public robot and UMI sources (150,872 windows).
We initialize EEF adapters from pretrained source embeddings and zero their output projections. After an initial adapter alignment phase with the backbone frozen, we jointly tune the full model with cosine learning-rate decay. For scene-grounded conditioning, \qwen encodes $I_0$ and structured window descriptions jointly.

\begin{table}[htbp]
\centering
\caption{\caplead{Four-stage training schedule} Stage~1 uses $I_0$, text and \prope. Stage~2 drops \prope and adds noisy goals (70/20/10 noise schedule). Stage~3 pairs $I_0$ with detailed text. Stage~4 adapts motion, video and goal targets to simulation and physical robot domains (Sections~\ref{sec:post_training} and~\ref{sec:post_real}).}
\label{tab:stage_summary}
\footnotesize
\tablelayout{1.17}
\begin{tabularx}{\linewidth}{@{}l Y Y l@{}}
\toprule
\head{Stage} & \head{Data and supervision} & \head{Conditioning and representation} & \head{Scope} \\
\midrule
1 \quad Egocentric & 60,000+\,h public ego video & $I_0$, audited text, \prope, 58D hands & Full backbone \\
2 \quad Cross-embodiment & 27 public interfaces (12.84M) & No \prope, noisy goal, 29D hands / native & Full backbone \\
3 \quad Alignment & 17 curated public sources (151k) & Scene-grounded $I_0$+text, 10/20D EEF & EEF adapters \\
3 \quad Joint tuning & 17 curated public sources (151k) & Scene-grounded $I_0$+text, 10/20D EEF & Full model \\
\midrule
\rowcolor{rowtint}
4 \quad Post-training & RoboTwin 2.0, RoboDojo, real arm & Global/local goal, memory, joint/EEF & Domain-specific \\
\bottomrule
\end{tabularx}
\end{table}

\section{Multi-Task and Long-Horizon Simulation Post-Training}
\label{sec:post_training}

Starting from the unified Stage~3 observed end-effector checkpoint (Section~\ref{sec:cpt_midtrain}), we first specialize \model for standardized multi-task and long-horizon simulation benchmarks.
We examine two complementary regimes: \textbf{RoboTwin~2.0}~\cite{chen2025robotwin2} (Section~\ref{sec:post_robotwin}), which tests broad 50-task bimanual dexterity and domain randomization under a single planner-free global visual goal, and \textbf{RoboDojo}~\cite{chen2026robodojo} (Section~\ref{sec:post_robodojo}), which stresses multi-stage visual recall, open-vocabulary sequencing, and precision execution via compact visual history memory.
For each benchmark, we present the task-specific post-training recipe, closed-loop inference design, and quantitative analysis together.

\subsection{RoboTwin 2.0: Planner-Free Global Goals and Closed-Loop Control}
\label{sec:post_robotwin}

While Stages~2 and~3 include RoboTwin~1.0~\cite{mu2025robotwin1}, downstream post-training and evaluation use \textbf{RoboTwin~2.0}~\cite{chen2025robotwin2}: we jointly post-train one policy across all 50 official tasks on the official clean and randomized training splits and freeze it for evaluation on disjoint seeds, without external planners or privileged simulator state.
Refactoring visual goal conditioning to full-episode terminal states and pairing it with task-matched closed-loop inference enables a single frozen checkpoint to serve all 50 tasks.

\para{Unified Representation and Data Sampling.}
Overhead and dual wrist views compose onto an aspect-preserving $320\times 368$ canvas encoded by frozen \wanvae (deterministic posterior mode, $46\times 40\times 16$ latents) at 50\,Hz over 29-frame windows (stride 4; up to $K=7$ blocks $\times 16 = 112$ future steps).
The 16D bimanual ALOHA-AgileX pose and gripper targets map losslessly to a Z-score-normalized 20D vector ($\text{XYZ}(3)+\rot(6)+\text{gripper}(1)$ per arm, $p=0.10$ state dropout) orthogonalized back to rigid poses via Gram-Schmidt at rollout; windows starting at $s\ge 16$ inject 4 preceding real frames into the first causal VAE slot ($p_{\text{ctx}}=0.5$) to bridge static $t=0$ starts and mid-episode rollouts.
After aligning bimanual instructions, we trim trailing stillness unless wrist geodesic rotation exceeds $1.0^\circ$. Five difficulty tiers set task weights (Appendix~\ref{app:robotwin_pertask}, Table~\ref{tab:app_rt_tiers}). Each task uses 20\% \texttt{demo\_clean} and 80\% \texttt{demo\_\allowbreak{}randomized}. We mix full-length starts, contact-event-anchored starts on fine-contact tasks and terminal-refinement windows.

\para{Planner-Free Global Visual Goal Refactoring.}
Every window of a trajectory spanning 500 to 900 frames targets the same post-trim terminal frame $O_{T-1}$, encoded by a standalone deterministic $T{=}1$ VAE pass. The only language input is the official task instruction (no planner or text dropout, Table~\ref{tab:goal_comparison}).
To match one-shot synthesis at $t=0$, the 48-layer visual MoE processes the goal with a learnable goal-type embedding and origin-anchored RoPE to prevent duration leakage. In Figure~\ref{fig:architecture}(b), $\mathbf{g}^{\sigma_g}$ attends only to itself and $(\mathbf{c}_{\text{vlm}},\mathbf{z}_0,\mathbf{s}_0)$. Video and action queries share this noised goal.
We apply a goal flow signal-to-noise shift of $5.0$ and widen the low-noise band to $\sigma_g\in[0.01,0.25]$. Dropping action/video attention to the goal on 10\% of draws while retaining all text supports wrist-camera servoing under occlusion.

\begin{table}[htbp]
\centering
\caption{\caplead{Visual goals across stages} Every RoboTwin window from an episode shares its terminal target. The model generates that goal at test time from the instruction and initial observations.}
\label{tab:goal_comparison}
\footnotesize
\tablelayout{1.13}
\begin{tabularx}{\linewidth}{@{}l Y Y@{}}
\toprule
\head{Design choice} & \head{Stages 2 and 3} & \head{RoboTwin post-training} \\
\midrule
Target frame & Local segment end ($\leq 112$ action steps) & Post-trim $O_{T-1}$ (500 to 900 frames) \\
Instruction & Local subtask caption (30\% coarse-task dropout) & Global task instruction (0\% dropout) \\
Window start & Tied to subtask & Sliding or event-anchored \\
VAE encoding & Stream \texttt{.sample()}; goal $T{=}1$ \texttt{.mode()} & Deterministic \texttt{.mode()} ($T{=}1$ goal, $320\times368$) \\
Flow draws (70\%) & Ordinary noise schedule & Signal-to-noise shift of 5.0 \\
Low noise (20\%) & $\sigma_g\in[0.01,0.10]$ & $\sigma_g\in[0.01,0.25]$ \\
Masked goal (10\%) & Hide goal (7\% fully unconditional) & Hide goal, retain 100\% of text \\
\bottomrule
\end{tabularx}
\end{table}

\para{Contact-Oriented Objective and Optimization.}
We keep the action, video and goal objectives of Eq.~\eqref{eq:total_loss} and replace $\mathcal{L}_{\text{rec}}$ with the $\sigma$-rescaled endpoint term $\mathcal{L}_{\text{end}}$ (Eq.~\eqref{eq:endpoint_l1}), using $(\lambda_{\text{act}}, \lambda_{\text{vid}}, \lambda_{\text{goal}}, \lambda_{\text{end}}) = (0.8, 0.2, 0.2, 0.1)$. Action noise has uniform weight $w(\sigma)\equiv 1$. A linear ramp across $K=7$ blocks gives the tail $2.5\times$ the head weight. We compute the $\sigma$-rescaled endpoint $L_1$ term in FP32 velocity space,
\begin{equation}
    \mathcal{L}_{\text{end}} = \frac{\|\hat{\mathbf{a}}_0 - \mathbf{a}\|_1}{\sigma} \equiv \big\|\mathbf{v}_{\theta}^{(a)} - \mathbf{v}_{\text{target}}^{(a)}\big\|_1 \qquad (\sigma>0),
    \label{eq:endpoint_l1}
\end{equation}
where we evaluate the right-hand side directly, including at $\sigma=0$. This combines quadratic $L_2$ transport with fine-grained $L_1$ contact alignment in normalized velocity space without dividing by $\sigma$.
We optimize the policy with fused AdamW, cosine learning-rate decay, gradient clipping at $1.0$, and FP32 EMA ($\text{decay}=0.999$).

\para{Closed-Loop Test-Time Inference.}
All evaluations run on the single frozen EMA checkpoint using strictly the official task instruction, three-view RGB observations, 16D proprioception, and the step counter, with zero privileged simulator state.
Each rollout maintains a 7-latent stride-4 causal video window, synthesizes $N_g=5$ terminal goal candidates at $t=0$ (selecting their $L_1$ geometric medoid), integrates 16-step action chunks, and holds wrist pose briefly across gripper transitions.
Selected per task according to contact dynamics (with no per-seed mixing), the runtime pairs sharp-goal single sampling with variance-reduced antithetic inlier averaging, stride-4 receding-horizon replanning (executing 8 of 16 steps), late proprioceptive goal deactivation under container occlusion, and two-stage proprioceptive stall recovery (soft goal refresh followed by safe-release arc retraction); exact sampling parameters and recovery thresholds are detailed in Appendix~\ref{app:robotwin_pertask}.

\para{Evaluation Protocol and Main Leaderboard Results.}
We evaluate all \textbf{50 official bimanual tasks}~\cite{chen2025robotwin2} across clean (\texttt{demo\_clean}) and randomized (\texttt{demo\_\allowbreak{}randomized}) scenes over the first 100 disjoint seeds per task and domain (\textbf{10,000 episodes}).
As shown in Table~\ref{tab:robotwin_main}, \model reaches \textbf{96.68\%} clean, \textbf{96.06\%} randomized, and \textbf{96.37\%} overall, achieving the highest overall rate among all compared VLA and WAM policies (while trailing Kairos slightly on clean scenes and WorldBridge on randomized scenes).

\begin{table}[htbp]
\centering
\caption{\caplead{RoboTwin 2.0 success rates (\%)} Each domain has 5,000 episodes. Bold marks column leaders. Baselines use source-reported aggregates; Appendix~\ref{app:robotwin_pertask} recomputes means from per-task scores, which can differ slightly.}
\label{tab:robotwin_main}
\footnotesize
\tablelayout{1.24}
\setlength{\tabcolsep}{14pt}
\begin{tabularx}{\linewidth}{@{}>{\columncolor{white}[0pt][\tabcolsep]}Y r r >{\columncolor{white}[\tabcolsep][0pt]}r@{}}
\toprule
\head{Policy} & \head{Clean (\%)} & \head{Randomized (\%)} & \head{Overall (\%)} \\
\midrule
\multicolumn{4}{@{}l}{\textcolor{jade}{\textbf{Vision-language-action policies}}}\\[1pt]
$\pi_0$~\cite{black2024pi_0,li2026lingbotva} & 65.92 & 58.40 & 62.16 \\
X-VLA~\cite{zheng2026xvla,bi2026motus} & 72.80 & 72.84 & 72.82 \\
$\pi_{0.5}$~\cite{intelligence2025pi_,li2026lingbotva} & 82.74 & 76.76 & 79.75 \\
ABot-M0~\cite{yang2026abotm0} & 86.06 & 85.08 & 85.57 \\
JoyAI-RA~0.1~\cite{zhang2026joyaira} & 90.48 & 89.28 & 89.88 \\
Hy-Embodied-0.5-VLA~\cite{zhang2026hyembodied} & 90.90 & 90.10 & 90.50 \\
ACE-Ego-0~\cite{li2026aceego0} & 91.12 & 90.62 & 90.87 \\
InternVLA-A1.5~\cite{ma2026internvla} & 93.30 & 93.00 & 93.15 \\
Qwen-RobotManip~\cite{yuan2026qwenrobotmanip} & 93.70 & 94.00 & 93.85 \\
\midrule
\multicolumn{4}{@{}l}{\textcolor{jade}{\textbf{World action models}}}\\[1pt]
Motus~\cite{bi2026motus} & 88.66 & 87.02 & 87.84 \\
Being-H0.7~\cite{luo2026beingh07} & 90.20 & 89.60 & 89.90 \\
4D-WAM~\cite{yang20264dwam} & 91.92 & 90.76 & 91.34 \\
Fast-WAM~\cite{yuan2026fastwam} & 91.88 & 91.78 & 91.83 \\
WAM4D~\cite{li2026wam4d} & 93.82 & 89.86 & 91.84 \\
LingBot-VA~\cite{li2026lingbotva} & 92.93 & 91.55 & 92.24 \\
AHA-WAM~\cite{cai2026ahawam} & 93.40 & 92.20 & 92.80 \\
LingBot-VA~2.0~\cite{zhang2026lingbotva2} & 93.80 & 93.40 & 93.60 \\
OpenWAM-$\alpha$~\cite{wang2026openwam} & 93.74 & 93.46 & 93.60 \\
Long-WAM (IDM)~\cite{huang2026longwam} & 94.70 & 94.20 & 94.45 \\
Motubrain~\cite{motubrainteam2026motubrain} & 95.80 & 96.08 & 95.94 \\
Kairos~\cite{kairos2026} & \textbf{96.90} & 95.20 & 96.05 \\
WorldBridge~\cite{cen2026worldbridge} & 96.16 & \textbf{96.30} & 96.23 \\
\rowcolor{rbluebg}
\focus{\model} & 96.68 & 96.06 & \focus{96.37} \\
\bottomrule
\end{tabularx}
\end{table}

\para{Per-Task Analysis and Closed-Loop Gains.}
Full 50-task breakdowns against 12 baselines appear in Appendix~\ref{app:robotwin_pertask} (Tables~\ref{tab:app_rt_clean} and~\ref{tab:app_rt_rand}). Three patterns stand out:
\begin{itemize}
    \item \textbf{Broad consistency across domains:} \model scores 100\% on 21/50 tasks per domain ($\ge 90\%$ on 45/50) with only a $0.62\text{\,pp}$ clean-to-randomized drop, leading or tying over half of all tasks in both domains.
    \item \textbf{Failure concentration on tight-clearance contact:} Of 363 total failures across 10,000 episodes, \textbf{41.6\% (151/363)} concentrate in three fine-contact tasks (\mbox{\texttt{hanging\_mug}}, \mbox{\texttt{turn\_switch}}, and \texttt{put\_\allowbreak{}object\_\allowbreak{}cabinet}), with \mbox{\texttt{hanging\_mug}} dropping $21\text{\,pp}$ under randomization, isolating tight-clearance contact alignment as the main remaining bottleneck.
    \item \textbf{Closed-loop test-time gains:} On fixed weights, antithetic inlier-mean sampling lowers alignment variance, stride-4 receding-horizon control sharpens contact tracking, late proprioceptive goal deactivation mitigates container occlusion, and two-stage stall recovery retries via soft goal refresh followed by safe-release retraction (Appendix~\ref{app:robotwin_pertask}).
\end{itemize}

\subsection{RoboDojo: Visual History Memory and Execution Bottleneck Analysis}
\label{sec:post_robodojo}

Whereas RoboTwin~2.0 emphasizes broad multi-task dexterity from a single global goal, RoboDojo~\cite{chen2026robodojo} adds delayed visual recall, open-vocabulary sequencing, and tight-clearance bimanual manipulation on the ARX-X5 platform (25\,Hz, overhead and dual wrist cameras composed onto the $320\times 384$ inverted-T canvas, 20D continuous observed EEF $\rot$ targets).
To address long-horizon memory demands, we augment \model with a \textbf{5-latent visual history-memory architecture and curriculum}, and then diagnose remaining execution bottlenecks through purely static, zero-API execution harnesses around the same frozen policy.
Beyond the 7,206 public RoboDojo windows (4.78\%) included in Stage~3 (Table~\ref{tab:app_eef}), post-training incorporates supplementary internal demonstrations to mitigate overfitting across long-horizon and open-ended tasks; accordingly, we report self-contained exploratory evaluations rather than leaderboard comparisons against official-data-only baselines.

\begin{figure}[htbp]
\centering
\includegraphics[width=\linewidth]{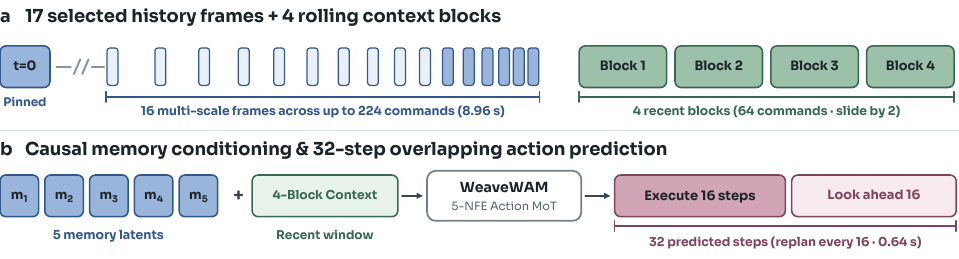}
\caption{\caplead{Five-latent visual history memory and 32-step horizon (RoboDojo)} (a)~Seventeen history frames (pinned $t{=}0$ plus 16 multi-scale causal frames spanning up to 224 commands; intervals schematic) precede four 16-command rolling context blocks that slide by 2 blocks when full. (b)~Compressing the 17 frames into 5 causal \wanvae memory latents conditions a 32-step action forecast, executing the first 16 commands ($0.64\text{\,s}$ at 25\,Hz) per replan.}
\label{fig:h5_memory}
\end{figure}

\para{Five-Latent Visual History Memory and 32-Step Action Horizon.}
Short sliding windows discard early task cues required for delayed matching, sequence recall, and multi-stage repetition.
Our history-memory module (Figure~\ref{fig:h5_memory}) prepends \textbf{5 compact causal \wanvae memory latents} encoding \textbf{17 visual memory frames} (the pinned episode-start frame at $t{=}0$ together with 16 multi-scale causal history frames spanning up to 224 commands, or $\sim 8.96\text{\,s}$ at 25\,Hz, sampled densely near the current step and more sparsely further back) on a fixed RoPE memory clock ahead of a 4-block short rolling context ($4\times 16 = 64$ commands, advancing by 2 blocks when full).
In parallel, the noisy action head predicts a \textbf{32-step horizon} ($2\times$ the 16-command execution chunk) for smooth cross-chunk continuity while clean history blocks remain 16 steps wide.

\para{Memory-Activation Curriculum and Large-LR Training.}
Within a single continuous post-training schedule (FP32 EMA decay $0.999$, supervising full-episode terminal visual goals under the official task instruction), we first activate visual memory through an \textbf{auxiliary multi-scale history-reconstruction objective} ($\lambda_{\text{hist}} = 0.10$, reconstructing masked past visual memory latents across far, mid, and near temporal scales) paired with stronger visual and goal supervision ($\lambda_{\text{vid}}=0.40$, $\lambda_{\text{goal}}=0.35$, context masking $p_{\text{ctx}}=0.15$) and a conservative action-branch learning rate ($3\times 10^{-6}$ vs.\ $6\times 10^{-6}$ on the video branch).

Once memory representations are activated, a smooth cosine transition enters a \textbf{large-LR action-focused regime}, raising the action-branch learning rate $4\times$ to $1.2\times 10^{-5}$ (annealing video LR to $4\times 10^{-6}$) while shifting loss emphasis to action flow matching ($\lambda_{\text{act}}: 0.70 \to 0.90$, $\lambda_{\text{end}} = 0.10$) and decaying auxiliary weights ($\lambda_{\text{hist}} \to 0.025$, $\lambda_{\text{vid}} \to 0.10$, $\lambda_{\text{goal}} \to 0.15$, $p_{\text{ctx}} \to 0.05$).

\para{Closed-Loop Inference and Static Execution Harnesses.}
A single frozen EMA checkpoint runs closed-loop strictly from the task instruction, three-view RGB observations, measured robot history, and the 17 visual memory frames.
Maintaining the 4-block rolling context (sliding by 2 blocks when full), the policy uses 5 Euler steps to synthesize a fresh visual goal ($\sigma_g = 0.02$) at $t=0$ and at each 2-block window slide, and 5 Euler steps to sample a 32-step action chunk, executing the first 16 commands at 25\,Hz ($\sim 0.64\text{\,s}$ per replan) with zero external planners, object detectors, or scripted motion primitives.
To analyze deployment bottlenecks and share practical engineering insights on long-horizon contact execution, we also evaluate lightweight \textbf{static execution harnesses} wrapped around the exact same frozen checkpoint: deterministic geometric/state routines that require \textbf{zero external APIs, zero additional learned models, and zero privileged simulator labels or rewards}.

\para{Benchmark Protocol and Results.}
RoboDojo~\cite{chen2026robodojo} comprises 42 distinct bimanual tasks in Isaac Sim, with its 12 Generalization tasks evaluated under both standard and randomized settings to yield \textbf{54 suites} (\textbf{2,100 valid episodes}) across five dimensions:
\textbf{Fine Manipulation}, \textbf{Long-Horizon}, and \textbf{Open} (open-vocabulary instructions) have 8 tasks each and \textbf{Memory} has 6 (50 episodes per task), while \textbf{Generalization} covers 24 standard and randomized suites (25 episodes each).
We average binary success within tasks, then across tasks per dimension, then across dimensions (20\% each). Because this policy uses supplementary internal demonstrations to limit overfitting, we omit official-data-only comparisons and leaderboard submission; the Open score partly reflects that extra training coverage and cannot establish zero-shot generalization.

Table~\ref{tab:robodojo_main} reports one frozen history-memory EMA checkpoint across all five dimensions (per-task scores in Appendix~\ref{app:robodojo_pertask}, Tables~\ref{tab:app_rd_core} and~\ref{tab:app_rd_gen}); because inference settings were selected per task on the evaluation set and matched outcomes substituted on three guarded tasks, both aggregates are exploratory.
Without external APIs, auxiliary models, or scripts, weighted binary SR reaches \textbf{28.53\%} (32.33 Score), led by Memory and Generalization.
Adding three low-touch, zero-API static harnesses (each editing under 26\% of outgoing commands while keeping the frozen policy in control of over 74\%) raises weighted SR to \textbf{31.48\%} ($+2.95\text{\,pp}$, Score \textbf{35.28}), improving Memory and Long-Horizon while leaving all other dimensions unchanged.

\begin{table}[htbp]
\centering
\caption{\caplead{RoboDojo outcomes by dimension} Success rate (SR, \%) and continuous progress (Score, 0 to 100). The last column gives the change in both SR and Score in percentage points (pp), since all three guarded tasks use binary scoring. Only Memory and Long-Horizon apply low-touch static harnesses.}
\label{tab:robodojo_main}
\footnotesize
\tablelayout{1.36}\setlength{\tabcolsep}{6.5pt}
\begin{tabularx}{\linewidth}{@{}>{\columncolor{white}[0pt][\tabcolsep]}Y r r r r r >{\columncolor{white}[\tabcolsep][0pt]}r@{}}
\toprule
& & \multicolumn{2}{c}{\head{Model only}} & \multicolumn{3}{c@{}}{\head{With low-touch harnesses}}\\
\cmidrule(lr){3-4}\cmidrule(l){5-7}
\head{Dimension} & \head{Episodes} & \head{Score} & \head{SR (\%)} & \head{Score} & \head{SR (\%)} & \head{Gain (pp)} \\
\midrule
Fine manipulation & 400 & 31.56 & 26.50 & 31.56 & 26.50 & 0.00 \\
Memory & 300 & 38.08 & 37.33 & 49.08 & 48.33 & \textcolor{jade}{+11.00} \\
Long-horizon & 400 & 25.71 & 18.00 & 29.46 & 21.75 & \textcolor{jade}{+3.75} \\
Open & 400 & 29.35 & 28.50 & 29.35 & 28.50 & 0.00 \\
Generalization & 600 & 36.96 & 32.33 & 36.96 & 32.33 & 0.00 \\
\midrule
\rowcolor{rbluebg}
\head{Weighted overall} & 2,100 & 32.33 & \focus{28.53} & 35.28 & \focus{31.48} & \focus{+2.95} \\
\bottomrule
\end{tabularx}
\end{table}

\para{Intrinsic Capabilities and Low-Touch Execution Harnesses.}
Even without harnesses (Appendix~\ref{app:robodojo_pertask}, Table~\ref{tab:app_rd_core}), the frozen history-memory policy demonstrates reliable ordered language following (\texttt{stack\_\allowbreak{}blocks\_\allowbreak{}by\_\allowbreak{}language}, succeeding across 34 of 38 requested color permutations), delayed memory recall (\mbox{\texttt{cover\_blocks}}, \texttt{match\_\allowbreak{}and\_\allowbreak{}pick\_\allowbreak{}from\_\allowbreak{}conveyor}), and multi-step dexterity (\mbox{\texttt{align\_blocks}}, \texttt{put\_\allowbreak{}bottles\_\allowbreak{}into\_\allowbreak{}dustbin}, \mbox{\texttt{build\_tower}}, \mbox{\texttt{insert\_tubes}}).
On harder long-horizon tasks, bare rollouts still show consistent high-level intent (e.g., targeting the exact matching tile group across all 50/50 Mahjong \mbox{\texttt{make\_kong}} episodes), whereas failures concentrate on tight-clearance insertion (\mbox{\texttt{insert\_key}}, \mbox{\texttt{deposit\_coin}}) and unassisted multi-cycle tracking (\mbox{\texttt{swap\_blocks}}, \texttt{imitate\_\allowbreak{}sorting\_\allowbreak{}sequence}).

Table~\ref{tab:robodojo_harness} quantifies how much local drift can be corrected around the same frozen policy using three deterministic, zero-API guards restricted to editing under 26\% of outgoing commands: press-count verification on \texttt{press\_\allowbreak{}by\_\allowbreak{}number}, bounded $\le 3\text{\,mm}/3^\circ$ final placement alignment on \mbox{\texttt{swap\_T}}, and stabilizing only the three-tile push on \mbox{\texttt{make\_kong}} before returning full closed-loop control to the policy.
Each low-touch guard lifts its task by $+30$ to $+34\text{\,pp}$, confirming that the frozen policy already supplies valid reaching, grasping, transport, and release timing while drifting mainly on exact repetition counts and tight contact tolerances.

\begin{table}[htbp]
\centering
\caption{\caplead{Three low-touch static execution harnesses} Each row covers 50 matched episodes. SR, gain (pp), and edited command share are percentages. All three tasks use binary scoring (Score equals SR), so the 54-suite weighted Score rises identically from 32.33 to 35.28. All guards use only policy output, RGB and proprioception, with zero external APIs, auxiliary models or privileged simulator state.}
\label{tab:robodojo_harness}
\footnotesize
\tablelayout{1.36}\setlength{\tabcolsep}{6.5pt}
\begin{tabularx}{\linewidth}{@{}>{\columncolor{white}[0pt][\tabcolsep]}l Y r r r >{\columncolor{white}[\tabcolsep][0pt]}r@{}}
\toprule
\head{Task} & \head{Low-touch guard} & \head{Edited (\%)} & \head{Base SR (\%)} & \head{New SR (\%)} & \head{Gain (pp)} \\
\midrule
Press by number & Count button presses & 9.12 & 62.00 & 94.00 & \textcolor{jade}{+32.00} \\
Swap T & Align within 3\,mm and $3^\circ$ & 15.90 & 2.00 & 36.00 & \textcolor{jade}{+34.00} \\
Make kong & Stabilize 3-tile push, return control & 25.73 & 8.00 & 38.00 & \textcolor{jade}{+30.00} \\
\midrule
\rowcolor{rbluebg}
\head{54-suite impact} & Weighted SR across all 5 dimensions &  & \focus{28.53} & \focus{31.48} & \focus{+2.95} \\
\bottomrule
\end{tabularx}
\end{table}

\para{Efficiency-Foresight Trade-Off Relative to Explicit Video Prediction.}
Although our RoboDojo run is not a controlled comparison against official-data-only baselines due to supplementary internal demonstrations (which notably affect Open coverage) and evaluation-set setting selection, contrasting our bare profile against VPP2~\cite{guo2026vpp2} highlights a clear architectural trade-off.
Trained strictly on official data without subtask planning, VPP2 reaches 32.26\% overall bare SR, outperforming our bare policy on Long-Horizon, Memory, and Fine/Precision while trailing on Generalization (especially visual randomization).
Notably, VPP2 adds a video-only RoboDojo post-training stage to synthesize an 8-second (17-frame) future video trajectory at every replan, whereas \model skips future video rollout and refreshes a single terminal goal every 1.28\,s for deployment simplicity and single-GPU speed (Section~\ref{sec:post_real}).
While differing training data and configurations prevent isolating one causal factor, this pattern suggests that video-free action-only inference suffices for short-to-medium horizons (RoboTwin~2.0 and real dual-arm tasks) while leaving multi-cycle tasks under-constrained; because even explicit 8-second video prediction scores 0\% on multi-turn \texttt{play\_\allowbreak{}tic\_\allowbreak{}tac\_\allowbreak{}toe} without VLM subtask decomposition~\cite{guo2026vpp2}, lightweight subtask or sparse keyframe planning is a natural next step atop \model's action-only backbone.

\section{Real-World Dual-Arm Control and Single-GPU Real-Time Deployment}
\label{sec:post_real}

We transfer the unified Stage~3 checkpoint to a physical Tianji Marvin dual-arm robot, detailing joint-space adaptation and sub-horizon goal conditioning (Section~\ref{sec:real_adapt}), the W4A16 NVFP4 action-only runtime on one RTX~5090 (Section~\ref{sec:real_runtime}), and physical dual-arm benchmarks (Section~\ref{sec:real_eval}).

\subsection{Joint-Space Adaptation and Sub-Horizon Goal Conditioning}
\label{sec:real_adapt}

We post-train \model on a physical Tianji Marvin dual-arm robot (dual 7-DoF arms with parallel-jaw grippers at 30\,Hz; overhead RealSense D435 and dual wrist D405 cameras), reusing our 7-block $\times$ 16-action layout, 480-token three-view \wanvae latents, 24\,Hz float-time RoPE, hybrid endpoint loss (Eqs.~\eqref{eq:total_loss} and~\eqref{eq:endpoint_l1}), and FP32 EMA ($\text{decay}=0.999$).
Relative to RoboTwin~2.0 (Section~\ref{sec:post_robotwin}), we introduce two physical-control adaptations:
(1)~native 16-DoF joint-space control via a lightweight joint adapter to avoid IK singularities and elbow flips during tight contact; and
(2)~local sub-horizon visual goals ($\le 112$ steps, $\sim 3.7\text{\,s}$), refreshed at each 7-block KV-cache reset~\cite{riemann2026riemann1} ($\sigma_g = 0.05$) under a single global instruction, better fitting 60 to 130\,s tasks with flexible completion orders.
Broad multi-task adaptation and balanced target-suite tuning yield one unified policy, trimming leading idle frames, mixing global instructions with subtask captions, and drawing 35\% of windows from grasping, insertion, or subtask transitions.

\subsection{Action-Only Quantized Runtime on a Single Consumer GPU}
\label{sec:real_runtime}

Because asymmetric block-causal attention skips future video denoising during control (Figure~\ref{fig:architecture}(b)), we fit the $\sim$31B model onto a single 32\,GB RTX~5090 without offload using a \textbf{W4A16 NVFP4} weight-only runtime (E2M1, group-16, fused SM120 top-8 kernel across the 48 routed video-MoE layers, 28.99B parameters, $\sim$93\%, following~\cite{ye2026dreamzero}).
This shrinks routed-expert weights $3.56\times$ ($57.98 \to 16.31\text{\,GB}$, $0.9955$ weight cosine) while keeping non-routed layers, the compiled 0.9B BF16 MoT action branch, and the 7-block KV cache in BF16.
At runtime (Figure~\ref{fig:runtime}), global prompts are pre-encoded offline (removing \qwen from VRAM), camera views encode incrementally via \wanvae, and the heavy video MoE runs only during 7-block goal synthesis and Euler step~1 to populate the chunk KV cache; \textbf{steps~2 to~10 of undistilled 10-NFE integration} execute exclusively on the BF16 Action MoT.
Static-shape CUDA graphs, mask-free sliced SDPA, and shared layer workspaces cap peak allocated VRAM at \textbf{25.30\,GiB}.

\begingroup\setlength{\intextsep}{6pt}
\begin{figure}[!htb]
\centering
\includegraphics[width=\linewidth]{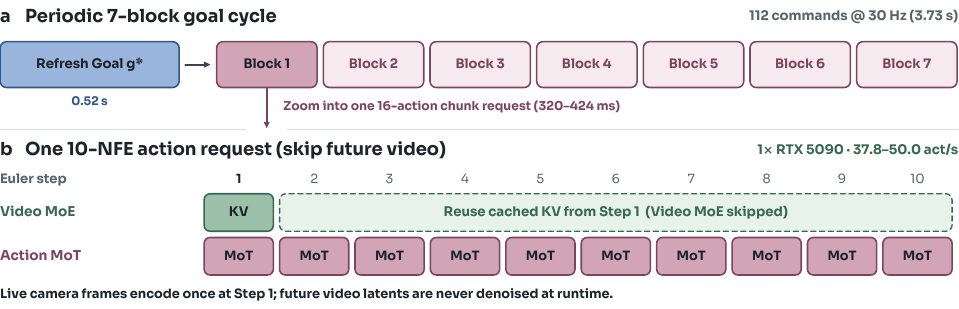}
\caption{\caplead{Single-GPU W4A16 action-only runtime on one RTX~5090} (a)~One periodic visual goal refresh ($0.52\text{\,s}$) spans seven 16-action blocks (112 commands at 30\,Hz). (b)~Within each 10-NFE chunk, the Video MoE runs only at Euler step~1 to encode live views and populate the KV cache, while steps~2 to~10 execute solely on the BF16 Action MoT branch without future video denoising.}
\label{fig:runtime}
\end{figure}

\endgroup

\para{Quantization Fidelity and Single-GPU Speed Benchmark.}
Across 16 matched real-robot windows ($\sigma_g = 0.05$), W4A16 NVFP4 closely tracks native BF16 ($0.9945$ goal cosine, $0.24^\circ$ mean paired joint difference, open-loop MAE $2.77^\circ$ \vs $2.73^\circ$, and 0.24\% to 0.28\% physical-action relative $L_2$).
Table~\ref{tab:real_speed} benchmarks W4A16 on one RTX~5090 across six recorded trajectories (3 val, 3 test) with live BF16 \wanvae encoding and undistilled 10-NFE integration: both modes exceed 30\,Hz (\textbf{37.76 to 49.95 actions/s}), with the deployed 7-block refresh mode keeping held-out test pooled relative $L_2$ error below 1\% (\textbf{0.98\%}).

\begin{table}[!htb]
\centering
\caption{\caplead{W4A16 NVFP4 runtime benchmark on one RTX 5090} Undistilled 31B real-robot policy with 10-NFE integration per 16-action chunk under the deployed CUDA-graph stack (25.30\,GiB peak allocated VRAM). Timing includes live BF16 \wanvae encoding; each 10-NFE goal refresh takes 0.52\,s. Errors are pooled normalized action relative $L_2$ against native BF16 (FP32 \wanvae) across all six recordings (3 val + 3 test) and the three held-out test recordings.}
\label{tab:real_speed}
\footnotesize
\tablelayout{1.22}
\begin{tabularx}{\linewidth}{@{}Y r r r r r r@{}}
\toprule
& \multicolumn{3}{c}{\head{Throughput and latency}} & \multicolumn{3}{c@{}}{\head{Relative $L_2$ action error}} \\
\cmidrule(lr){2-4}\cmidrule(l){5-7}
\head{Goal refresh mode} & \head{Actions/s} & \head{ms/chunk} & \head{vs.\ 30\,Hz} & \head{All 6 (pooled)} & \head{Test 3 (pooled)} & \head{Worst req.} \\
\midrule
W4A16, none & \head{49.95} & 320 & $1.66\times$ & 0.90\% & 1.27\% & 9.36\% \\
W4A16, every 7 blocks & \head{37.76} & 424 & $1.26\times$ & 0.75\% & 0.98\% & 2.71\% \\
\bottomrule
\end{tabularx}
\end{table}

\subsection{Physical Dual-Arm Manipulation Benchmarks}
\label{sec:real_eval}

We evaluate one frozen multi-task EMA checkpoint in W4A16 NVFP4 on one RTX~5090 using strictly three-view RGB, joint proprioception, and the global instruction (no planner or privileged state).
Following Riemann-1.0~\cite{riemann2026riemann1}, we report \textbf{Success Rate (SR)} and milestone \textbf{Progress Success Rate (PSR)} over 20 trials each on two long-horizon tasks: \textbf{Ordered Cube Stacking} (building a color-ordered four-layer tower; 4 milestones) and \textbf{Desk Organization} (placing four tabletop items into a box in any order, then reorienting and inserting a slender pen into its holder; 6 milestones).
As summarized in Table~\ref{tab:real_world_main}, \model achieves the highest mean success rate among compared policies (85.00\%), completing 18/20 stacking trials (90.00\% SR, 97.50\% PSR) and 16/20 desk trials (80.00\% SR, 96.67\% PSR, tying the best reported desk-organization SR).

\begin{table}[!htb]
\centering
\caption{\caplead{Physical trials under W4A16 (\%)} Success (SR) and milestone progress (PSR) in percent. We ran 20 trials per task. Baselines come from Riemann-1.0~\cite{riemann2026riemann1}, including its 5B reproduction of DreamZero. The mean weights the two tasks equally from exact unrounded per-task scores.}
\label{tab:real_world_main}
\footnotesize
\tablelayout{1.22}\setlength{\tabcolsep}{6.4pt}
\begin{tabularx}{\linewidth}{@{}>{\columncolor{white}[0pt][\tabcolsep]}Y l r r r r r >{\columncolor{white}[\tabcolsep][0pt]}r@{}}
\toprule
& & \multicolumn{2}{c}{\head{Cube stacking (\%)}} & \multicolumn{2}{c}{\head{Desk organization (\%)}} & \multicolumn{2}{c@{}}{\head{Mean (\%)}} \\
\cmidrule(lr){3-4}\cmidrule(lr){5-6}\cmidrule(l){7-8}
\head{Method} & \head{Family} & \head{SR} & \head{PSR} & \head{SR} & \head{PSR} & \head{SR} & \head{PSR} \\
\midrule
LingBot-VLA~\cite{wu2026lingbotvla} & VLA & 15.0 & 31.5 & 20.0 & 76.9 & 17.50 & 54.20 \\
$\pi_{0.5}$~\cite{intelligence2025pi_} & VLA & 40.0 & 59.0 & 40.0 & 73.1 & 40.00 & 66.05 \\
G0.5~\cite{galaxea2026g05} & VLA & 80.0 & 89.5 & \textbf{80.0} & 93.4 & 80.00 & 91.45 \\
\midrule
DreamZero (5B)~\cite{ye2026dreamzero} & WAM & 15.0 & 20.0 & 15.0 & 33.3 & 15.00 & 26.65 \\
$\tau_0$-WM~\cite{zhou2026tau0wm} & WAM & 15.0 & 26.2 & 20.0 & 57.2 & 17.50 & 41.70 \\
LingBot-VA~\cite{li2026lingbotva} & WAM & 40.0 & 66.6 & 40.0 & 80.1 & 40.00 & 73.35 \\
Riemann-1.0~\cite{riemann2026riemann1} & WAM & 85.0 & 91.6 & \textbf{80.0} & 95.2 & 82.50 & 93.40 \\
\rowcolor{rbluebg}
\focus{\model} & WAM & \head{90.0} & \head{97.5} & \head{80.0} & \head{96.7} & \head{85.00} & \head{97.08}\\
\bottomrule
\end{tabularx}
\end{table}

\begin{figure}[!htb]
\centering
\includegraphics[width=0.92\linewidth]{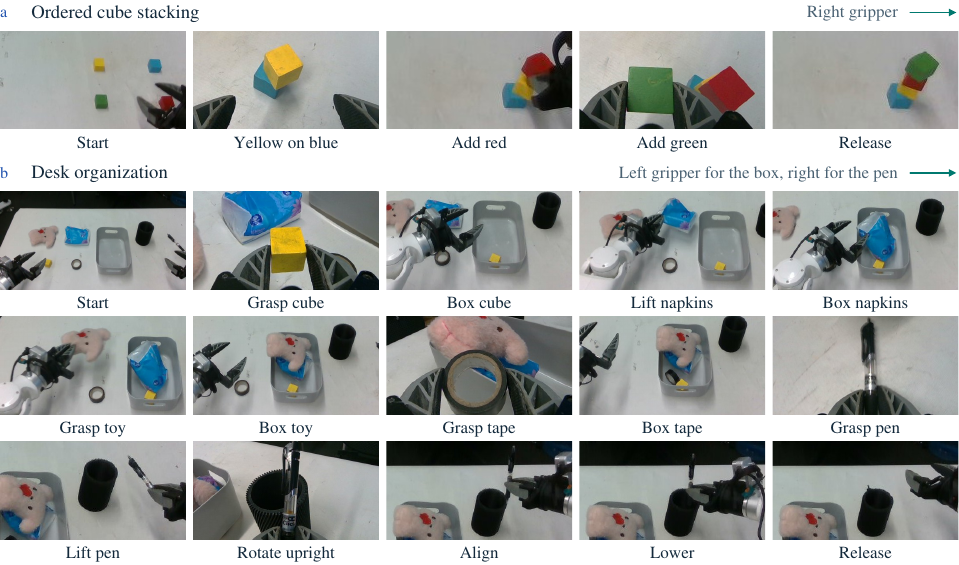}
\caption{\caplead{Autonomous physical rollouts under W4A16 NVFP4 on one RTX~5090} Top: the right arm stacks blue, yellow, red, and green cubes in order. Bottom three strips: the left arm places four tabletop items into the box before the right arm reorients and inserts the pen into its holder (time runs left to right).}
\label{fig:real_rollouts}
\end{figure}

Figure~\ref{fig:real_rollouts} illustrates one complete autonomous rollout per task.
Notably, both stacking failures reached 3/4 layers, and all four desk-organization failures reached 5/6 milestones and failed solely at final slender-pen insertion, echoing the tight-clearance contact bottleneck observed on RoboTwin~2.0.

\section{Related Work}
\label{sec:related}

\para{Video Foundation Models.}
Video generation has scaled rapidly from latent diffusion models~\cite{blattmann2023align,blattmann2023stable} to large Diffusion Transformers~\cite{peebles2023scalable,yang2025cogvideox,wan2025wan,agarwal2025cosmos,agarwal2026cosmos, chen2026skipdit}, and \lingbot~\cite{ma2026lingbotvideo} introducing a sparse MoE architecture tailored to embodied world simulation.
Recent generators further accelerate sampling and adapt pretrained bidirectional backbones for streaming rollout and real-time interactive world simulation via diffusion forcing~\cite{chen2024diffusion}, few-step distribution-matching~\cite{chen2025flashdmd} and causal distillation~\cite{yin2025causvid}, self-forcing~\cite{huang2025selfforcing}, and playable world modeling such as Matrix-Game~4.0~\cite{zhang2026matrixgame40harnessingvideo}, while \prope~\cite{li2025prope} and detailed prompt enhancement~\cite{yang2025cogvideox,wan2025wan} improve geometric and semantic controllability.
\model builds on this trajectory by adapting this backbone into a block-causal generator conditioned on head-camera \prope and rubric-verified structured captions.

\para{World Action Models.}
Early WAMs infer actions from generated video plans via inverse dynamics~\cite{du2024learning,bharadhwaj2024gen2act,liang2024dreamitate,feng2025vidar,chen2025large} or hierarchical video-VLA coupling~\cite{zhang2026veoact,zhang2026qwen}.
More recent approaches condition policies on predictive video latents~\cite{hu2024video,liao2025genie,jia2025video2act,zheng2025flare,yan2026svam} or jointly model visual dynamics and actions~\cite{guo2024prediction,zhang2025up,li2025unified,zhu2025unified,ma2026dit4dit,kim2026cosmospolicy,yuan2026fastwam,yan2026robustwam,ye2026dreamzero,li2026lingbotva,zhang2026lingbotva2,li2026wallwm,agibot2026geact2,bi2026motus,motubrainteam2026motubrain,wang2026openwam,li2026wam4d,yang20264dwam,cai2026ahawam,kairos2026,huang2026longwam,cen2026worldbridge}, while noting that naive action co-training can erode visual generalization~\cite{mishra2026understanding,zhang2026uam}.
Whereas VPP2~\cite{guo2026vpp2} distills a bidirectional event-level video planner~\cite{song2023consistency} before training a LoRA-coupled MoT action expert~\cite{liang2025mixture}, and Riemann-1.0~\cite{riemann2026riemann1} relies on latent pseudo-actions in early pre-training, \model maintains a unified block-causal MoE-MoT transformer end-to-end across explicit 58D egocentric hand pre-training, visual-goal cross-embodiment training, and observed EEF mid-training.
The resulting action-only policy runs on a single consumer GPU (Section~\ref{sec:real_runtime}).

\para{Visual Goal-Conditioned World Action Models.}
SuSIE~\cite{black2023zero} uses an image-editing diffusion model to propose visual subgoals for a low-level policy, while ViGAR~\cite{gong2026vigar} pairs a visual subgoal planner with an executor that jointly predicts short-horizon video and actions.
HumanWAM-Goal~\cite{ma2026openhumanwam} accepts a goal image as an optional conditioning input, and GoWAM~\cite{lv2026gowam} uses subgoal prediction as auxiliary supervision before deploying a distilled policy without explicit visual goals.
ProWAM~\cite{zhang2026prowam} and \model both allow the action policy to use predicted visual goals without generating dense video rollouts at inference; however, ProWAM's visual pathway does not attend to action tokens, whereas \model explicitly conditions next-state visual prediction on demonstrated actions during training while reusing a self-generated goal across live-feedback action chunks at execution.

\para{Egocentric Human-to-Robot Pre-Training.}
Scaling manipulation beyond costly robot teleoperation has motivated large-scale open-source egocentric video and glove corpora~\cite{damen2018epic,grauman2022ego4d,hoque2025egodex,buildai2025egocentric100k,ropedia2026xperience10m,punamiya2026egoverse,psibot2025syndata}.
A growing line of human-to-robot VLA and diffusion policies pre-train or co-train on 3D hand trajectories extracted from first-person human videos, including EgoMimic~\cite{kareer2024egomimic}, EgoZero~\cite{liu2025egozero}, EgoVLA~\cite{yang2025egovla}, Being-H0~\cite{luo2025beingh0}, H-RDT~\cite{bi2025hrdt}, VITRA~\cite{li2025vitra}, and ACE-Ego-0~\cite{li2026aceego0}.
Most recently, egocentric pre-training has extended directly to World Action Models: Being-H0.7~\cite{luo2026beingh07} and DexLaWAM~\cite{zhao2026dexlawam} learn latent world-action representations from egocentric hand-object interactions, EgoWAM~\cite{li2026egowam} studies non-pixel DINO and 3D-flow prediction targets on in-the-wild human videos, EgoGenesis~\cite{yan2026egogenesis} introduces projective memory and Action-3D RoPE for egocentric video-action modeling, and Song et~al.~\cite{song2026lendmeyourhands} systematically explore egocentric-only WAM pre-training at 17.5k-hour scale.
\model scales publicly available egocentric video-action pre-training to over 60,000 hours within a single $\sim$31B causal MoE-MoT backbone, pairing anti-hindsight VLM-audited dense captions with Stage~1-exclusive Block-Aligned Radial $\tanh$ \prope that resolves 6-DoF head-motion drift and cleanly hands off into goal-conditioned robotic stages.

\para{Generalizable Robot Policies and Cross-Embodiment Data.}
VLA policies and action-chunking models transfer multimodal representations to single-arm and bimanual control~\cite{zhao2023learning,brohan2023rt,kim2024openvla,black2024pi_0,intelligence2025pi_,liu2024rdt,wen2025dexvla,zheng2026xvla,lee2025molmoact,zhong2025flowvla,sun2026atomvla,guo2026xiaomirobotics1}, augmented by spatial alignment~\cite{zhang2026vlm4vla,song2025reconvla,li2025spatialforcing}, latent or hybrid action heads~\cite{chen2026villax,liu2025hybridvla}, motion foresight~\cite{lin2025hifvla,hu2026bagelvla}, and hierarchical VLM planning~\cite{zhang2024hirt,shi2025hi,chen2025fastinslow,cui2025openhelix}.
Across robotic platforms, publicly available teleoperation, simulation, and handheld UMI corpora~\cite{collaboration2023openx,khazatsky2024droid,walke2023bridgedata,jang2022bcz,bu2025agibot,wu2025robocoin,wu2025robomind,tian2025interndata,jiang2025galaxea,nasiriany2024robocasa,nasiriany2026robocasa365,chen2025robotwin2,chi2024umi,zhang2026hyembodied} enable broad cross-embodiment coverage.
\model weaves these publicly available human, UMI, simulated, and robotic corpora together through calibrated finger-to-gripper mapping, explicit visual goal conditioning, and standardized observed EEF mid-training.

\section{Conclusion}
\label{sec:conclusion}

We introduced \textbf{\model}, a $\sim$31B-parameter sparse Mixture-of-Experts causal world action model showing that strong generalist manipulation policies can be pre-trained and mid-trained exclusively on publicly available open-source and open-access research corpora.
By weaving 60,000+ hours of curated egocentric human video (Egocentric-100K, Xperience-10M, EgoVerse, and Ego4D) with open-source UMI, exoskeleton-glove, simulated, and robotic datasets under asymmetric block-causal attention, \model separates self-generated visual goals from action-conditioned future dynamics during training while enabling sparse goal reuse and fast, video-free closed-loop action updates during execution.

Evaluated on the official 50-task RoboTwin~2.0 benchmark over 10,000 episodes, a single \model policy achieves \textbf{96.68\%} on \texttt{demo\_clean}, \textbf{96.06\%} on \texttt{demo\_randomized}, and \textbf{96.37\%} overall, achieving the highest overall success rate among compared baselines in Table~\ref{tab:robotwin_main}.
On the 54-suite (42-task) RoboDojo benchmark, our 5-latent history-memory post-training strategy achieves \textbf{28.53\%} binary SR (32.33 Score) model-only and \textbf{31.48\%} SR (35.28 Score) with three low-touch, zero-API static execution harnesses, illuminating both intrinsic instruction-following and memory competence and remaining long-horizon execution boundaries.
On one RTX~5090, our deployed W4A16 NVFP4 policy completed 18 of 20 ordered cube-stacking trials (90.00\% SR / 97.50\% PSR) and 16 of 20 desk-organization trials (80.00\% SR / 96.67\% PSR), sustaining \textbf{37.76 to 49.95 actions/s} ($1.26\times$ to $1.66\times$ the 30\,Hz command rate) at 25.30\,GiB peak memory under undistilled 10-NFE integration.

\para{Limitations and Future Work.}
Three experimental boundaries remain for future investigation.
First, while our full four-stage pipeline demonstrates strong downstream transfer, controlled cross-stage ablations isolating the independent gain of Stage~1 egocentric pre-training from Stages~2 and~3 at 31B scale remain to be conducted.
Second, our RoboDojo results include supplementary internal demonstrations and per-task inference selection and should therefore be read as exploratory capability diagnostics rather than controlled official-data-only leaderboard entries.
Third, our physical evaluation covers 20 trials per task under W4A16 quantization, and both simulation failure concentration (41.6\% of RoboTwin failures in three tight-clearance tasks) and physical failures (4/4 desk-organization failures at final pen insertion) point to fine-grained contact alignment, online goal-refresh tail latency, and lightweight subtask planning for multi-cycle long-horizon tasks as the highest-impact directions for future work.

\printbibliography

\clearpage
\appendix
\begingroup
\AtBeginEnvironment{tabularx}{\setlength{\extrarowheight}{0pt}}
\setlength{\intextsep}{6pt plus 1pt minus 1pt}
\setlength{\floatsep}{6pt plus 1pt minus 1pt}
\setlength{\textfloatsep}{7pt plus 1pt minus 1pt}
\titlespacing*{\section}{0pt}{1.0\baselineskip}{0.45\baselineskip}
\section{Egocentric Captioning Principles and Judge Rubric}
\label{app:caption_judge}

To produce faithful, unambiguous language conditioning for Stage~1 egocentric pre-training (Section~\ref{sec:captioning}), structured caption generation enforces four evidence-aware annotation principles before independent VLM rubric auditing (Table~\ref{tab:app_rubric}):
\begin{itemize}
    \item \textbf{Anti-hindsight boundary grounding.} The initial state is grounded exclusively in the first provided frame. The event-wide entity registry stays distinct from the initial scene, so later-visible objects, identities, attributes, and contacts are never backfilled into Frame~0, and the final state records only the observable endpoint without assuming task completion.
    \item \textbf{Explicit bimanual roles and relations.} Hand identity follows the performer's own left and right rather than screen position. Each transition distinguishes active and assisting roles (steadying, supporting, handovers) while preserving tools, manipulated parts, and source-target relations; hands merge only when visibly performing the same action on the same object with matching roles.
    \item \textbf{Specific actions within evidence limits.} Uncertain object identities use conservative names while preserving visible motion. Touching, grasping, lifting, placing, and releasing remain distinct, and visibility and contact are tracked separately without inferring unseen steps across occlusions, sampling gaps, or clip cutoffs.
    \item \textbf{Viewpoint-aware event coverage.} Captions retain significant task-related wearer movement and viewpoint shifts alongside hand actions, judging object motion relative to stable scene references without inferring unseen body posture when only camera motion is visible.
\end{itemize}
Each language (\texttt{en} and \texttt{zh}) is verified independently against the event frames on the nine-dimension binary rubric in Table~\ref{tab:app_rubric} before checking cross-language agreement.

\begin{table}[htbp]
\centering
\caption{\caplead{Automated caption verification} The independent VLM judge scores nine pass/fail criteria against the event frames in \texttt{en} and \texttt{zh} (Section~\ref{sec:captioning}). P0 carries 90 points and P1 carries 10.}
\label{tab:app_rubric}
\footnotesize
\tablelayout{.94}
\begin{tabularx}{\linewidth}{@{}l c r Y@{}}
\toprule
\head{Criterion} & \head{Priority} & \head{Points} & \head{Evidence required} \\
\midrule
Action completion & P0 & 14 & The action and degree of completion are visible. \\
Hand assignment & P0 & 14 & Active and assisting roles follow the wearer's left and right. \\
Object relations & P0 & 14 & Object, part, tool, support, source and destination match. \\
Temporal order & P0 & 14 & The caption preserves sequence, overlap and duration. \\
Visual grounding & P0 & 10 & Occlusions and cutoffs leave hidden outcomes unresolved. \\
Action coverage & P0 & 14 & Key actions, assisting hands and state changes are present. \\
Body and viewpoint & P0 & 10 & Relevant turns, travel and viewpoint shifts are described. \\
\midrule
Attributes and mechanics & P1 & 5 & Secondary attributes and local motions match the frames. \\
Bilingual consistency & P1 & 5 & English and Chinese agree on facts and uncertainty. \\
\bottomrule
\end{tabularx}
\end{table}

\clearpage
\section{Training Dataset Inventories}
\label{app:datasets}

Tables~\ref{tab:app_stage2} and~\ref{tab:app_eef} list the 27 Stage~2 cross-embodiment interfaces and 17 curated Stage~3 EEF sources.

\begin{table}[!htb]
\centering
\caption{\caplead{Stage 2 training windows} Read down each half. The 27 open interfaces (12.84M windows) include 3D hands sampled from Stage~1, PSI Glove~\cite{psibot2025syndata}, BaiHu~\cite{openloong2025baihu}, TRLC-DK1~\cite{trlc2025dk1}, Kuavo4Pro~\cite{wu2025robocoin}, and RoboChallenge~\cite{robochallenge2025}.}
\label{tab:app_stage2}
\scriptsize
\tablelayout{.92}
\begin{tabularx}{\linewidth}{@{}>{\columncolor{white}[0pt][\tabcolsep]}Y r @{\hspace{25pt}} Y >{\columncolor{white}[\tabcolsep][0pt]}r@{}}
\toprule
\head{Source} & \head{Windows} & \head{Source} & \head{Windows} \\
\midrule
UMI DualGripper & 4,813,016 & RoboTwin~1.0 ALOHA-AgileX & 59,516 \\
Human Data 3D Hand & 2,318,057 & RoboChallenge UR5 & 46,179 \\
AgiBot G1 & 1,737,109 & RoboMIND UR 1RGB & 29,038 \\
InternData-A1 SplitAloha & 688,342 & LIBERO Panda & 28,413 \\
RoboCasa GR1 & 624,434 & BaiHu GR2 & 26,707 \\
InternData-M1 Franka & 608,681 & BaiHu QINGLOONG & 22,181 \\
Franka Robotiq & 570,789 & BaiHu & 13,576 \\
OpenX DROID Franka & 283,025 & Bi DK1 Follower & 11,464 \\
Galaxea Open-World & 240,431 & RoboCOIN Agilex Cobot & 10,840 \\
AgiBot A2 & 180,830 & RoboChallenge Franka & 7,707 \\
PSI Glove & 162,330 & RoboMIND Franka 1RGB & 6,911 \\
DROID Panda & 158,723 & RoboCOIN MMK2 Head & 5,437 \\
Kuavo4Pro Dex Hand & 93,834 & RoboCOIN AlphaBot2 & 3,544 \\
InternData-A1 Franka1 & 85,550 & \cellcolor{rbluebg}\focus{Total, 27 interfaces} & \cellcolor{rbluebg}\focus{12,836,664} \\
\bottomrule
\end{tabularx}
\end{table}

\begin{table}[!htb]
\centering
\caption{\caplead{Stage 3 observed end-effector data} Draw probabilities use exponent 0.43 and a $10\times$ cap. Hours measure the duration of the windows (displayed entries are rounded independently and sum to 173.50 vs.\ the exact 173.49 total). Eleven sources are bimanual and six are single-arm.}
\label{tab:app_eef}
\scriptsize
\tablelayout{.92}
\begin{tabularx}{\linewidth}{@{}>{\columncolor{white}[0pt][\tabcolsep]}Y c r r >{\columncolor{white}[\tabcolsep][0pt]}r@{}}
\toprule
\head{Source} & \head{Arms} & \head{Windows} & \head{Hours} & \head{Draw share} \\
\midrule
AgiBot G1~\cite{bu2025agibot} & 2 & 35,944 & 38.23 & 12.26\% \\
InternData-A1 Lift2~\cite{tian2025interndata} & 2 & 22,036 & 24.45 & 9.93\% \\
InternData-A1 SplitAloha~\cite{tian2025interndata} & 2 & 17,691 & 19.64 & 9.05\% \\
AgiBot A2~\cite{bu2025agibot} & 2 & 15,515 & 16.81 & 8.54\% \\
RoboTwin~1.0~\cite{mu2025robotwin1} & 2 & 12,071 & 14.99 & 7.67\% \\
RoboDojo ARX-X5~\cite{chen2026robodojo} & 2 & 7,206 & 9.76 & 6.14\% \\
InternData-A1 Franka2~\cite{tian2025interndata} & 1 & 6,725 & 7.46 & 5.97\% \\
InternData-A1 Franka1~\cite{tian2025interndata} & 1 & 5,891 & 6.24 & 5.63\% \\
HunYuan UMI~\cite{zhang2026hyembodied} & 2 & 5,808 & 6.40 & 5.60\% \\
RoboCasa GR1~\cite{nasiriany2024robocasa} & 2 & 5,712 & 8.10 & 5.56\% \\
Galaxea Open-World~\cite{jiang2025galaxea} & 2 & 5,582 & 8.94 & 5.52\% \\
InternData-A1 Genie1~\cite{tian2025interndata} & 2 & 3,648 & 4.03 & 4.58\% \\
RS02 RealSource World~\cite{realman2025realsource} & 2 & 3,616 & 4.04 & 4.56\% \\
DROID Panda~\cite{khazatsky2024droid} & 1 & 1,566 & 2.33 & 3.19\% \\
RoboChallenge UR5~\cite{robochallenge2025} & 1 & 885 & 0.99 & 2.50\% \\
RoboChallenge Franka~\cite{robochallenge2025} & 1 & 847 & 0.95 & 2.44\% \\
RoboMIND Franka 1RGB~\cite{wu2025robomind} & 1 & 129 & 0.14 & 0.86\% \\
\midrule
\rowcolor{rbluebg}
\focus{All 17 sources} & & \head{150,872} & \head{173.49} & \head{100.00\%} \\
\bottomrule
\end{tabularx}
\end{table}

\FloatBarrier
\section{RoboTwin 2.0 Post-Training Details and Per-Task Results}
\label{app:robotwin_pertask}

\para{Closed-Loop Test-Time Inference Details.}
At $t=0$, the frozen EMA checkpoint synthesizes $N_g=5$ terminal goal candidates using 24 Euler steps and selects their $L_1$ geometric medoid at $\sigma_g=0.05$, holding wrist pose for 2 steps across gripper transitions.
Four task-matched inference mechanisms are configured by contact dynamics without per-seed mixing:
(1)~single sharp-goal sampling ($K_a=1$) preserves unimodal precision;
(2)~clustered inlier-mean sampling draws $K_a=4$ antithetic noise samples and averages inliers within $1.5\,\mathrm{cm}$ of the 3D medoid in continuous 20D $\rot$ space;
(3)~stride-4 receding-horizon control executes 8 of 16 predicted steps to tighten contact tracking while preserving VAE/RoPE alignment; and
(4)~for container or cabinet occlusion, late proprioceptive goal deactivation engages once $t \ge 112$ after grasp plus $\ge 4\,\mathrm{cm}$ bimanual motion (or post-grasp release), while stalls trigger a first-stage non-dropping soft goal refresh (5-latent context at $\sigma_g^{\text{retry}}=0.20$) followed by second-stage safe-release retraction along a $+6\,\mathrm{cm}$ arc with 3-latent context and smooth classifier-free guidance (CFG) retry scheduling.

\begin{table}[!htb]
\centering
\caption{\caplead{Task sampling during RoboTwin 2.0 post-training} Each task uses a 20/80 split between clean and randomized scenes. Short-throw switch variants receive $3.5\times$ weight within their task.}
\label{tab:app_rt_tiers}
\scriptsize
\tablelayout{.95}
\setlength{\tabcolsep}{4pt}
\begin{tabularx}{\linewidth}{@{}l r r r Y@{}}
\toprule
\head{Tier} & \head{Tasks} & \head{Each} & \head{Total} & \head{Task assignment} \\
\midrule
P0 \quad Fine contact & 2 & 4.00\% & 8.00\% & \texttt{Hanging mug, turn switch} \\
P1 \quad Complex & 8 & 3.00\% & 24.00\% & \texttt{Put bottles dustbin, put object cabinet, rotate QR code, move stapler pad, open microwave, place bread skillet, stack bowls three, handover block} \\
P2a \enspace Bimanual & 2 & 2.40\% & 4.80\% & \texttt{Place object basket, scan object} \\
P2b \enspace Multi-shape & 1 & 2.20\% & 2.20\% & \texttt{Pick diverse bottles} \\
Base\, Standard & 37 & 1.65\% & 61.00\% & Remaining tasks with equal weight ($61\%/37$) \\
\bottomrule
\end{tabularx}
\end{table}

\clearpage
\begin{table}[!t]
\centering
\caption{\caplead{Clean scenes (Easy)} Success (\%) over 100 disjoint episodes per task. Bold marks row leaders, including ties. The blue column shows \model. The key follows Table~\ref{tab:app_rt_rand}.}
\label{tab:app_rt_clean}
\scriptsize
\tablelayout{1.15}
\setlength{\tabcolsep}{2.15pt}
\begin{tabularx}{\linewidth}{@{}Y >{\raggedleft\arraybackslash}p{20pt}>{\raggedleft\arraybackslash}p{27pt}*{10}{>{\raggedleft\arraybackslash}p{23.5pt}} >{\columncolor{rbluebg}[2.15pt][0pt]\raggedleft\arraybackslash}p{23.5pt}@{}}
\toprule
\head{Task} & $\pi_0$ & \mbox{X-VLA} & $\pi_{0.5}$ & Motus & JoyAI & Hy & ACE & Fast & \mbox{W4D} & LB & AHA & MB & \focus{Ours} \\
\midrule
Adjust Bottle & 99 & \best{100} & \best{100} & 89 & \best{100} & 99 & \best{100} & \best{100} & \best{100} & 90 & \best{100} & 99 & \best{100} \\
Beat Block Hammer & 79 & 92 & 96 & 95 & 95 & 99 & 98 & 99 & 99 & 96 & \best{100} & \best{100} & \best{100} \\
Blocks Ranking RGB & 80 & 83 & 92 & 99 & 94 & 99 & 98 & \best{100} & \best{100} & 99 & \best{100} & \best{100} & 97 \\
Blocks Ranking Size & 14 & 67 & 49 & 75 & 81 & 93 & 89 & 94 & 98 & 94 & 98 & \best{100} & \best{100} \\
Click Alarmclock & 77 & 99 & 98 & \best{100} & 64 & \best{100} & 52 & \best{100} & \best{100} & 99 & \best{100} & \best{100} & \best{100} \\
\specialrule{.15pt}{.75pt}{.75pt}
Click Bell & 71 & \best{100} & 99 & \best{100} & 81 & \best{100} & 66 & \best{100} & \best{100} & \best{100} & \best{100} & \best{100} & \best{100} \\
Dump Bin Bigbin & 88 & 79 & 92 & 95 & 97 & 96 & \best{100} & 97 & 92 & 89 & 99 & 99 & 93 \\
Grab Roller & 98 & \best{100} & \best{100} & \best{100} & \best{100} & \best{100} & \best{100} & \best{100} & \best{100} & \best{100} & \best{100} & \best{100} & \best{100} \\
Handover Block & 47 & 73 & 66 & 86 & 99 & 93 & 96 & 95 & 96 & 99 & 96 & \best{100} & 98 \\
Handover Mic & 97 & 0 & 98 & 78 & \best{100} & 87 & 91 & 99 & 94 & 94 & 99 & \best{100} & 99 \\
\specialrule{.15pt}{.75pt}{.75pt}
Hanging Mug & 14 & 23 & 18 & 38 & 31 & 37 & 29 & 58 & 64 & 40 & \best{85} & 55 & 77 \\
Lift Pot & 80 & 99 & 96 & 96 & \best{100} & 99 & \best{100} & \best{100} & \best{100} & \best{100} & \best{100} & \best{100} & \best{100} \\
Move Can Pot & 68 & 89 & 51 & 34 & 97 & 94 & \best{100} & 90 & 96 & 94 & 78 & 99 & \best{100} \\
Move Pillbottle Pad & 67 & 73 & 84 & 93 & 98 & 96 & \best{100} & \best{100} & \best{100} & 99 & \best{100} & \best{100} & \best{100} \\
Move Playingcard Away & 74 & 93 & 96 & \best{100} & 99 & 98 & \best{100} & \best{100} & \best{100} & \best{100} & \best{100} & \best{100} & \best{100} \\
\specialrule{.15pt}{.75pt}{.75pt}
Move Stapler Pad & 41 & 78 & 56 & 83 & 93 & \best{94} & 90 & 77 & 79 & 91 & 88 & 85 & \best{94} \\
Open Laptop & 71 & 93 & 90 & 95 & 96 & 99 & \best{100} & 98 & \best{100} & 92 & 98 & \best{100} & 99 \\
Open Microwave & 4 & 79 & 34 & 95 & 97 & 72 & 91 & 62 & 61 & 82 & 40 & \best{100} & 99 \\
Pick Diverse Bottles & 69 & 58 & 81 & 90 & 85 & 88 & 84 & 80 & \best{98} & 89 & 89 & 95 & 96 \\
Pick Dual Bottles & 59 & 47 & 93 & 96 & 95 & 82 & 89 & \best{100} & \best{100} & \best{100} & 98 & \best{100} & \best{100} \\
\specialrule{.15pt}{.75pt}{.75pt}
Place A2B Left & 43 & 48 & 87 & 88 & 99 & 77 & 95 & 95 & 97 & 97 & \best{100} & \best{100} & 99 \\
Place A2B Right & 39 & 36 & 87 & 91 & 97 & 74 & 90 & 93 & 94 & 97 & 96 & 95 & \best{100} \\
Place Bread Basket & 62 & 81 & 77 & 91 & 88 & 95 & 92 & 91 & 93 & 97 & 89 & 97 & \best{98} \\
Place Bread Skillet & 66 & 77 & 85 & 86 & 92 & 94 & 94 & 90 & 93 & 95 & 91 & 95 & \best{97} \\
Place Burger Fries & 81 & 94 & 94 & 98 & 99 & 99 & 98 & 96 & 96 & 97 & 99 & 99 & \best{100} \\
\specialrule{.15pt}{.75pt}{.75pt}
Place Can Basket & 55 & 49 & 62 & 81 & 71 & 91 & 78 & 71 & 87 & 81 & 81 & 85 & \best{97} \\
Place Cans Plasticbox & 63 & 97 & 94 & 98 & \best{100} & \best{100} & \best{100} & 99 & \best{100} & \best{100} & \best{100} & \best{100} & \best{100} \\
Place Container Plate & 97 & 97 & 99 & 98 & 96 & 98 & 98 & 96 & 98 & 99 & \best{100} & 97 & \best{100} \\
Place Dual Shoes & 59 & 79 & 75 & 93 & 90 & 94 & 95 & 94 & 96 & 94 & 91 & 93 & \best{97} \\
Place Empty Cup & 91 & \best{100} & \best{100} & 99 & \best{100} & \best{100} & \best{100} & \best{100} & \best{100} & \best{100} & \best{100} & \best{100} & \best{100} \\
\specialrule{.15pt}{.75pt}{.75pt}
Place Fan & 66 & 80 & 87 & 91 & 91 & 96 & 94 & 96 & \best{100} & 99 & \best{100} & 97 & 98 \\
Place Mouse Pad & 20 & 70 & 60 & 66 & 89 & 88 & 96 & 83 & 96 & 93 & 93 & 97 & \best{100} \\
Place Object Basket & 67 & 44 & 80 & 81 & 90 & 86 & \best{93} & 89 & 88 & 91 & 81 & 89 & 84 \\
Place Object Scale & 57 & 52 & 86 & 88 & 90 & 90 & 95 & 90 & \best{99} & 96 & 96 & 97 & 96 \\
Place Object Stand & 82 & 86 & 91 & 98 & 95 & 94 & 95 & 90 & 98 & \best{99} & 94 & 97 & 98 \\
\specialrule{.15pt}{.75pt}{.75pt}
Place Phone Stand & 49 & 88 & 81 & 87 & 95 & 91 & 91 & 97 & 94 & 97 & \best{98} & 97 & 95 \\
Place Shoe & 76 & 96 & 92 & 99 & 99 & 98 & \best{100} & 96 & \best{100} & 98 & 91 & \best{100} & \best{100} \\
Press Stapler & 44 & 92 & 87 & 93 & 87 & 88 & 98 & 90 & 97 & 85 & 98 & \best{100} & 99 \\
Put Bottles Dustbin & 65 & 74 & 84 & 81 & \best{95} & 89 & 94 & \best{95} & 87 & 87 & 83 & 87 & 90 \\
Put Object Cabinet & 73 & 46 & 80 & 88 & 87 & 78 & 82 & \best{94} & 81 & 85 & 91 & 92 & 81 \\
\specialrule{.15pt}{.75pt}{.75pt}
Rotate QRCode & 74 & 34 & 89 & 89 & 83 & 93 & 94 & 93 & 95 & \best{96} & 90 & 90 & \best{96} \\
Scan Object & 55 & 14 & 72 & 67 & \best{98} & 91 & 95 & 89 & 92 & 96 & 94 & 94 & 93 \\
Shake Bottle & 94 & \best{100} & 99 & \best{100} & \best{100} & \best{100} & \best{100} & \best{100} & \best{100} & \best{100} & \best{100} & \best{100} & \best{100} \\
Shake Bottle Horizontally & 98 & 99 & 99 & \best{100} & \best{100} & \best{100} & \best{100} & \best{100} & \best{100} & \best{100} & \best{100} & \best{100} & 99 \\
Stack Blocks Three & 72 & 6 & 91 & 91 & 60 & 98 & 87 & 95 & 98 & 99 & 99 & \best{100} & 99 \\
\specialrule{.15pt}{.75pt}{.75pt}
Stack Blocks Two & 93 & 92 & 97 & \best{100} & 95 & 98 & \best{100} & \best{100} & \best{100} & \best{100} & \best{100} & \best{100} & \best{100} \\
Stack Bowls Three & 77 & 76 & 77 & 79 & 80 & \best{87} & 80 & 80 & 83 & 86 & 79 & 86 & 86 \\
Stack Bowls Two & 94 & 96 & 95 & 98 & 95 & 98 & 96 & 92 & 96 & 94 & \best{100} & 92 & 98 \\
Stamp Seal & 46 & 76 & 79 & 93 & 90 & 85 & 94 & 90 & 96 & 96 & 98 & \best{100} & \best{100} \\
Turn Switch & 41 & 40 & 62 & \best{84} & 71 & 50 & 59 & 61 & 60 & 44 & 70 & 82 & 82 \\
\midrule
\head{Domain mean} & 65.92 & 72.88 & 82.74 & 88.66 & 90.48 & 90.90 & 91.12 & 91.88 & 93.82 & 92.90 & 93.40 & 95.80 & \textbf{96.68} \\
\bottomrule
\end{tabularx}
\end{table}

\clearpage
\begin{table}[!t]
\centering
\caption{\caplead{Randomized scenes (Hard)} Success (\%) over 100 disjoint episodes per task. The final row pools both domains for all 13 models. Bold marks row leaders, including ties.}
\label{tab:app_rt_rand}
\scriptsize
\tablelayout{1.20}
\setlength{\tabcolsep}{2.15pt}
\begin{tabularx}{\linewidth}{@{}Y >{\raggedleft\arraybackslash}p{20pt}>{\raggedleft\arraybackslash}p{27pt}*{10}{>{\raggedleft\arraybackslash}p{23.5pt}} >{\columncolor{rbluebg}[2.15pt][0pt]\raggedleft\arraybackslash}p{23.5pt}@{}}
\toprule
\head{Task} & $\pi_0$ & \mbox{X-VLA} & $\pi_{0.5}$ & Motus & JoyAI & Hy & ACE & Fast & \mbox{W4D} & LB & AHA & MB & \focus{Ours} \\
\midrule
Adjust Bottle & 95 & 99 & 99 & 93 & \best{100} & 99 & \best{100} & \best{100} & 99 & 94 & \best{100} & \best{100} & \best{100} \\
Beat Block Hammer & 84 & 88 & 93 & 88 & 91 & 99 & 92 & 97 & 97 & 98 & 94 & \best{100} & \best{100} \\
Blocks Ranking RGB & 63 & 83 & 85 & 97 & 93 & 99 & 97 & \best{100} & 97 & 98 & 98 & \best{100} & \best{100} \\
Blocks Ranking Size & 5 & 74 & 26 & 63 & 75 & 94 & 91 & 98 & 84 & 96 & 98 & \best{100} & \best{100} \\
Click Alarmclock & 68 & 99 & 89 & \best{100} & 56 & \best{100} & 38 & \best{100} & \best{100} & \best{100} & \best{100} & \best{100} & 99 \\
\specialrule{.15pt}{.75pt}{.75pt}
Click Bell & 48 & \best{100} & 66 & \best{100} & 70 & 99 & 71 & \best{100} & \best{100} & \best{100} & \best{100} & \best{100} & \best{100} \\
Dump Bin Bigbin & 83 & 77 & 97 & 91 & 99 & 98 & 97 & 96 & 94 & 96 & 92 & \best{100} & 97 \\
Grab Roller & 94 & \best{100} & \best{100} & \best{100} & \best{100} & \best{100} & \best{100} & \best{100} & \best{100} & \best{100} & \best{100} & \best{100} & \best{100} \\
Handover Block & 31 & 37 & 57 & 73 & 93 & 73 & 85 & 81 & 93 & 78 & 85 & 95 & \best{96} \\
Handover Mic & 97 & 0 & 97 & 63 & 99 & 98 & 94 & \best{100} & 94 & 96 & 99 & \best{100} & \best{100} \\
\specialrule{.15pt}{.75pt}{.75pt}
Hanging Mug & 11 & 27 & 17 & 38 & 28 & 33 & 31 & 62 & 57 & 28 & \best{78} & 43 & 56 \\
Lift Pot & 72 & \best{100} & 85 & 99 & 99 & 99 & \best{100} & \best{100} & 88 & 99 & \best{100} & \best{100} & \best{100} \\
Move Can Pot & 48 & 86 & 55 & 74 & 87 & 99 & 98 & 88 & 97 & 97 & 83 & \best{100} & 96 \\
Move Pillbottle Pad & 46 & 71 & 61 & 96 & 99 & 96 & \best{100} & 99 & 99 & 99 & 99 & \best{100} & \best{100} \\
Move Playingcard Away & 65 & 98 & 84 & 96 & 95 & 96 & 98 & \best{100} & \best{100} & 99 & \best{100} & \best{100} & \best{100} \\
\specialrule{.15pt}{.75pt}{.75pt}
Move Stapler Pad & 24 & 73 & 42 & 85 & \best{96} & 95 & 89 & 64 & 76 & 79 & 77 & 93 & 84 \\
Open Laptop & 81 & \best{100} & 96 & 91 & \best{100} & 98 & 98 & \best{100} & 66 & 94 & 97 & 99 & \best{100} \\
Open Microwave & 32 & 71 & 77 & 91 & 99 & 64 & 85 & 45 & 65 & 86 & 46 & \best{100} & 98 \\
Pick Diverse Bottles & 31 & 36 & 71 & 91 & 90 & 72 & 86 & 85 & 92 & 82 & 85 & 89 & \best{95} \\
Pick Dual Bottles & 37 & 36 & 63 & 90 & 93 & 82 & 88 & 96 & 99 & 99 & 99 & \best{100} & \best{100} \\
\specialrule{.15pt}{.75pt}{.75pt}
Place A2B Left & 47 & 49 & 82 & 79 & 96 & 75 & 96 & 93 & 86 & 93 & 92 & \best{99} & 98 \\
Place A2B Right & 34 & 36 & 84 & 87 & 92 & 78 & 94 & \best{99} & 79 & 95 & 92 & \best{99} & 98 \\
Place Bread Basket & 46 & 71 & 64 & 94 & 91 & 93 & 93 & 93 & 97 & 95 & 94 & 99 & \best{100} \\
Place Bread Skillet & 49 & 67 & 66 & 83 & 89 & 90 & 89 & \best{93} & 87 & 90 & 87 & \best{93} & \best{93} \\
Place Burger Fries & 76 & 94 & 87 & 98 & 93 & 98 & \best{100} & 99 & 97 & 95 & 98 & \best{100} & 98 \\
\specialrule{.15pt}{.75pt}{.75pt}
Place Can Basket & 46 & 52 & 62 & 76 & 73 & 81 & 82 & 69 & 83 & 84 & \best{94} & 93 & 92 \\
Place Cans Plasticbox & 45 & 98 & 84 & 94 & 98 & \best{100} & 98 & 96 & \best{100} & 99 & \best{100} & \best{100} & \best{100} \\
Place Container Plate & 92 & 95 & 95 & 99 & 99 & 99 & \best{100} & \best{100} & 91 & 97 & 96 & \best{100} & 99 \\
Place Dual Shoes & 51 & 88 & 75 & 87 & 97 & 95 & 96 & 88 & 97 & 89 & \best{99} & 95 & \best{99} \\
Place Empty Cup & 85 & 98 & 99 & 98 & \best{100} & \best{100} & \best{100} & \best{100} & \best{100} & \best{100} & \best{100} & \best{100} & \best{100} \\
\specialrule{.15pt}{.75pt}{.75pt}
Place Fan & 71 & 75 & 85 & 87 & 92 & \best{98} & 93 & 96 & 95 & 93 & 87 & 97 & 97 \\
Place Mouse Pad & 20 & 70 & 39 & 68 & 82 & 93 & 95 & 89 & 97 & 96 & 82 & 97 & \best{99} \\
Place Object Basket & 70 & 39 & 76 & 87 & 88 & 85 & 89 & 88 & 90 & 88 & 80 & \best{93} & 88 \\
Place Object Scale & 52 & 74 & 80 & 85 & 87 & 89 & 92 & 97 & 97 & 95 & 87 & \best{100} & \best{100} \\
Place Object Stand & 68 & 88 & 85 & 97 & 93 & 98 & 94 & 94 & \best{100} & 96 & 93 & 97 & 99 \\
\specialrule{.15pt}{.75pt}{.75pt}
Place Phone Stand & 53 & 87 & 81 & 86 & 95 & 94 & 98 & \best{99} & 81 & 97 & 96 & 93 & 98 \\
Place Shoe & 76 & 95 & 93 & 97 & \best{100} & \best{100} & \best{100} & 99 & 99 & 98 & 96 & 97 & \best{100} \\
Press Stapler & 37 & 98 & 83 & 98 & 81 & 80 & 98 & 97 & 94 & 82 & 99 & \best{100} & \best{100} \\
Put Bottles Dustbin & 56 & 77 & 79 & 79 & \best{97} & 85 & 93 & 90 & 85 & 91 & 96 & 87 & 94 \\
Put Object Cabinet & 60 & 48 & 79 & 71 & 86 & 83 & 79 & 89 & 53 & 87 & 89 & \best{93} & 79 \\
\specialrule{.15pt}{.75pt}{.75pt}
Rotate QRCode & 70 & 33 & 87 & 73 & 82 & 98 & 95 & 89 & 95 & 91 & 90 & 93 & \best{99} \\
Scan Object & 42 & 36 & 65 & 66 & 96 & 94 & \best{97} & 92 & 68 & 91 & 90 & 90 & 94 \\
Shake Bottle & 91 & \best{100} & 97 & 97 & \best{100} & 99 & \best{100} & \best{100} & 99 & 97 & \best{100} & \best{100} & \best{100} \\
Shake Bottle Horizontally & 92 & \best{100} & 99 & 98 & \best{100} & 99 & \best{100} & \best{100} & 99 & 99 & \best{100} & \best{100} & 99 \\
Stack Blocks Three & 52 & 10 & 76 & 95 & 62 & 97 & 82 & 97 & 97 & 98 & 98 & \best{100} & 99 \\
\specialrule{.15pt}{.75pt}{.75pt}
Stack Blocks Two & 79 & 87 & \best{100} & 98 & 93 & 99 & \best{100} & \best{100} & \best{100} & 98 & 99 & \best{100} & \best{100} \\
Stack Bowls Three & 75 & 86 & 71 & 87 & 81 & 83 & 85 & 81 & 84 & 83 & 82 & \best{90} & \best{90} \\
Stack Bowls Two & 95 & 93 & 96 & 98 & 93 & 97 & 98 & 98 & 95 & 98 & \best{100} & 98 & 96 \\
Stamp Seal & 33 & 82 & 55 & 92 & 90 & 81 & \best{100} & 94 & 87 & 97 & 90 & 98 & \best{100} \\
Turn Switch & 42 & 61 & 54 & 78 & 76 & 49 & 57 & 59 & 64 & 45 & 74 & \best{84} & 74 \\
\midrule
\head{Domain mean} & 58.40 & 72.84 & 76.76 & 87.02 & 89.28 & 90.06 & 90.62 & 91.78 & 89.86 & 91.50 & 92.20 & \textbf{96.08} & 96.06 \\
\head{Combined mean} & 62.16 & 72.86 & 79.75 & 87.84 & 89.88 & 90.48 & 90.87 & 91.83 & 91.84 & 92.20 & 92.80 & 95.94 & \textbf{96.37} \\
\bottomrule
\end{tabularx}
\noteunder{\textbf{Column key.} The first four baselines are $\pi_0$~\cite{black2024pi_0,li2026lingbotva}, X-VLA~\cite{zheng2026xvla,bi2026motus}, $\pi_{0.5}$~\cite{intelligence2025pi_,li2026lingbotva} and Motus~\cite{bi2026motus}. The remaining abbreviations denote JoyAI-RA~0.1~\cite{zhang2026joyaira}, Hy-Embodied-0.5-VLA~\cite{zhang2026hyembodied}, ACE-Ego-0~\cite{li2026aceego0}, Fast-WAM~\cite{yuan2026fastwam}, WAM4D (\mbox{W4D})~\cite{li2026wam4d}, LingBot-VA~\cite{li2026lingbotva}, AHA-WAM~\cite{cai2026ahawam} and Motubrain~\cite{motubrainteam2026motubrain}, in that order.}
\noteunder{\textbf{Averages.} Tables~\ref{tab:app_rt_clean} and~\ref{tab:app_rt_rand} average the displayed task scores. Table~\ref{tab:robotwin_main} uses reported aggregate scores, so a few baseline averages differ slightly.}
\end{table}

\clearpage
\section{RoboDojo Results by Task and Evaluation Setting}
\label{app:robodojo_pertask}

Tables~\ref{tab:app_rd_core} and~\ref{tab:app_rd_gen} report results for 42 tasks across 54 evaluation suites (2,100 valid episodes) for one frozen 5-latent history-memory EMA checkpoint; overall metrics weight the five evaluation dimensions equally.

\begin{table}[!htb]
\centering
\caption{\caplead{Core tasks} Each of 30 tasks has 50 episodes. Blank entries denote tasks evaluated without static harnesses. Base SR (\%) and With harness SR (\%) are percentages; Score is continuous progress (0 to 100).}
\label{tab:app_rd_core}
\scriptsize
\tablelayout{1.08}
\setlength{\tabcolsep}{7pt}
\begin{tabularx}{\linewidth}{@{}>{\columncolor{white}[0pt][\tabcolsep]}l Y r r >{\columncolor{white}[\tabcolsep][0pt]}r@{}}
\toprule
\head{Dimension} & \head{Task} & \head{Base SR (\%)} & \head{Score} & \head{With harness (\%)} \\
\midrule
\head{Fine manipulation} & \texttt{Build tower} & 80.00 & 82.00 &  \\
 & \texttt{Deposit coin} & 0.00 & 4.00 &  \\
 & \texttt{Fasten screws} & 2.00 & 13.40 &  \\
 & \texttt{Insert key} & 0.00 & 14.70 &  \\
 & \texttt{Insert tubes} & 74.00 & 82.40 &  \\
 & \texttt{Play xylophone} & 8.00 & 8.00 &  \\
 & \texttt{Plug in charger} & 6.00 & 6.00 &  \\
 & \texttt{Pour balls into vase} & 42.00 & 42.00 &  \\
\rowcolor{rowtint}
 & \head{Mean, 400 episodes} & \textbf{26.50} & 31.56 & 26.50 \\
\addlinespace[1.9pt]
\head{Memory} & \texttt{Cover blocks} & 90.00 & 92.50 &  \\
 & \texttt{Imitate sorting sequence} & 0.00 & 2.00 &  \\
 & \texttt{Match and pick from conveyor} & 70.00 & 70.00 &  \\
 & \texttt{Press by number} & 62.00 & 62.00 & \focus{94.00} \\
 & \texttt{Swap T} & 2.00 & 2.00 & \focus{36.00} \\
 & \texttt{Swap blocks} & 0.00 & 0.00 &  \\
\rowcolor{rowtint}
 & \head{Mean, 300 episodes} & \textbf{37.33} & 38.08 & \textbf{48.33} \\
\addlinespace[1.9pt]
\head{Long-horizon} & \texttt{Classify objects} & 4.00 & 11.90 &  \\
 & \texttt{Fill egg holder} & 0.00 & 6.30 &  \\
 & \texttt{Fill pen holder} & 20.00 & 39.30 &  \\
 & \texttt{Make kong} & 8.00 & 8.00 & \focus{38.00} \\
 & \texttt{Organize table} & 18.00 & 40.50 &  \\
 & \texttt{Play stacking toy} & 0.00 & 1.00 &  \\
 & \texttt{Play tic-tac-toe} & 0.00 & 2.60 &  \\
 & \texttt{Put bottles into dustbin} & 94.00 & 96.10 &  \\
\rowcolor{rowtint}
 & \head{Mean, 400 episodes} & \textbf{18.00} & 25.71 & \textbf{21.75} \\
\addlinespace[1.9pt]
\head{Open} & \texttt{Align blocks} & 96.00 & 96.00 &  \\
 & \texttt{Classify objects by language} & 6.00 & 8.00 &  \\
 & \texttt{General pickup} & 44.00 & 44.00 &  \\
 & \texttt{Pick from conveyor by image} & 0.00 & 0.00 &  \\
 & \texttt{Pour by language} & 0.00 & 0.00 &  \\
 & \texttt{Solve equation} & 0.00 & 0.00 &  \\
 & \texttt{Stack blocks by language} & 82.00 & 84.80 &  \\
 & \texttt{Store tools in toolbox} & 0.00 & 2.00 &  \\
\rowcolor{rowtint}
 & \head{Mean, 400 episodes} & \textbf{28.50} & 29.35 & 28.50 \\
\bottomrule
\end{tabularx}
\end{table}

\begin{table}[!htb]
\centering
\caption{\caplead{Generalization} The 12 tasks each have 25 standard and 25 randomized episodes without harnesses. SR (\%) is binary success rate and Score is continuous progress (0 to 100); combined values average both settings.}
\label{tab:app_rd_gen}
\scriptsize
\tablelayout{1.10}
\setlength{\tabcolsep}{6.5pt}
\begin{tabularx}{\linewidth}{@{}>{\columncolor{white}[0pt][\tabcolsep]}Y r r r r r >{\columncolor{white}[\tabcolsep][0pt]}r@{}}
\toprule
& \multicolumn{2}{c}{\head{Standard}} & \multicolumn{2}{c}{\head{Randomized}} & \multicolumn{2}{c@{}}{\head{Combined}} \\
\cmidrule(lr){2-3}\cmidrule(lr){4-5}\cmidrule(l){6-7}
\head{Task} & \head{SR (\%)} & \head{Score} & \head{SR (\%)} & \head{Score} & \head{SR (\%)} & \head{Score} \\
\midrule
\texttt{Arrange largest number} & 16.00 & 21.80 & 4.00 & 4.60 & 10.00 & 13.20 \\
\texttt{Fold clothes} & 72.00 & 77.60 & 52.00 & 56.80 & 62.00 & 67.20 \\
\texttt{Hang mugs} & 4.00 & 12.20 & 4.00 & 7.00 & 4.00 & 9.60 \\
\texttt{Make toast} & 24.00 & 34.00 & 4.00 & 7.00 & 14.00 & 20.50 \\
\texttt{Pack objects into box} & 16.00 & 37.20 & 4.00 & 15.20 & 10.00 & 26.20 \\
\texttt{Pour liquid into cup} & 68.00 & 68.00 & 52.00 & 52.00 & 60.00 & 60.00 \\
\texttt{Push T} & 56.00 & 56.00 & 56.00 & 56.00 & 56.00 & 56.00 \\
\texttt{Sort nesting dolls by size} & 28.00 & 28.00 & 16.00 & 16.00 & 22.00 & 22.00 \\
\texttt{Stack blocks} & 56.00 & 62.00 & 80.00 & 82.40 & 68.00 & 72.20 \\
\texttt{Stack bowls} & 88.00 & 89.20 & 52.00 & 56.80 & 70.00 & 73.00 \\
\texttt{Store laptop and headphones} & 16.00 & 24.00 & 8.00 & 23.20 & 12.00 & 23.60 \\
\texttt{Sweep blocks} & 0.00 & 0.00 & 0.00 & 0.00 & 0.00 & 0.00 \\
\midrule
\rowcolor{rowtint}
\head{Mean, 24 suites} & 37.00 & 42.50 & 27.67 & 31.42 & \head{32.33} & 36.96 \\
\bottomrule
\end{tabularx}
\noteunder{Across 54 suites (42 distinct tasks) with equal weight per dimension, the 5-latent history-memory policy achieves 28.53\% SR (32.33 Score) bare and 31.48\% SR (35.28 Score) with three low-touch static harnesses (Table~\ref{tab:robodojo_main}).}
\end{table}
\endgroup

\end{document}